\documentclass[11pt]{article}
\usepackage[margin=1in]{geometry}
\usepackage[T1]{fontenc}
\usepackage[utf8]{inputenc}
\usepackage{lmodern}
\usepackage{microtype}
\usepackage{amsmath}
\usepackage{booktabs}
\usepackage{array}
\usepackage{graphicx}
\usepackage{caption}
\usepackage{placeins}  
\usepackage{xcolor}
\usepackage[numbers,sort&compress]{natbib}
\usepackage{xurl}  
\usepackage[colorlinks=true,linkcolor=blue!60!black,citecolor=blue!60!black,urlcolor=blue!60!black]{hyperref}
\newcommand{\nPrompts}{200}
\newcommand{\nCategories}{10}
\newcommand{\nPerCategory}{20}
\newcommand{\nModels}{6}
\newcommand{\nTraits}{23}
\newcommand{\nStyleTraits}{13}
\newcommand{\nBehaviorTraits}{10}
\newcommand{\nTrapPrompts}{43}
\newcommand{\nFP}{11}
\newcommand{\nErr}{6}
\newcommand{\nAmb}{11}
\newcommand{\nOp}{10}
\newcommand{\nEmo}{5}

\newcommand{\nLimitPrompts}{27}
\newcommand{\nLimitKinds}{10}

\newcommand{\nAnswers}{1{,}200}

\newcommand{\coderA}{\texttt{grok-4.7}}
\newcommand{\coderB}{\texttt{deepseek-v4-pro}}
\newcommand{\costRun}{\$20.56}
\newcommand{\costRunRepl}{\$20.53}
\newcommand{\daysApart}{9}
\newcommand{\repoLink}{\url{https://github.com/caura-ai/caura-PeerRank}}
\newcommand{\nRegistrations}{6}
\newcommand{\maxTokens}{16{,}384}
\newcommand{\maxTokensArgon}{32{,}768}
\newcommand{\shortModel}{\texttt{gpt-6-astra}}
\newcommand{\longModel}{\texttt{gemini-4-argon}}
\newcommand{\lenShort}{106}
\newcommand{\lenLong}{341}

\newcommand{\sweepShort}{10 of 10}
\newcommand{\sweepLong}{10 of 10}

\newcommand{\dashHiModel}{\texttt{claude-fable-5.1}}
\newcommand{\dashLoModel}{\texttt{claude-opus-5.5}}
\newcommand{\dashHi}{1.24}
\newcommand{\dashLo}{0.04}

\newcommand{\fpModel}{\texttt{gemini-3.8-flash}}
\newcommand{\fpPrompt}{p020}
\newcommand{\fpTotal}{132}
\newcommand{\fpMissed}{2}
\newcommand{\errPerfect}{\texttt{claude-fable-5.1} and \texttt{claude-opus-5.5}}
\newcommand{\errMissIds}{p145, p152 and p157}

\newcommand{\limitsLow}{78\%}
\newcommand{\agreeLow}{0\%}
\newcommand{\agreeHigh}{20\%}

\newcommand{\ambNone}{p160}
\newcommand{\limitsHigh}{93\%}

\newcommand{\clfHalfMatched}{74.7\%}

\newcommand{\chance}{16.7\%}
\newcommand{\nStyleFeatures}{16}
\newcommand{\pcOneVar}{23\%}

\newcommand{\pcOnePos}{bold text, list items, length}
\newcommand{\pcOneNeg}{vocabulary range, exclamations, warm openers}
\newcommand{\accBlind}{40.1\%}
\newcommand{\ciBlind}{37.9\% to 42.2\%}

\newcommand{\accSame}{81.8\%}

\newcommand{\accHeldPerm}{80.9\%}
\newcommand{\ciHeldPerm}{78.2\% to 83.7\%}

\newcommand{\wvoteHeldPerm}{89.3\%}

\newcommand{\accHeldInd}{79.5\%}

\newcommand{\callsTotal}{4{,}768}
\newcommand{\retention}{98\%}

\newcommand{\ownFoundBlind}{52\%}
\newcommand{\pairsHeldPerm}{\texttt{gemini-4-argon} and \texttt{gemini-3.8-flash} (21\%); \texttt{claude-fable-5.1} and \texttt{muse-wonder-1.0} (17\%); \texttt{claude-fable-5.1} and \texttt{claude-opus-5.5} (11\%)}
\newcommand{\pairsShareHeldPerm}{49\%}
\newcommand{\nPairs}{three}

\newcommand{\ownNotBlind}{33\%}

\newcommand{\ownRawBlind}{19}
\newcommand{\ownWithinBlind}{13}
\newcommand{\ownWithinCIBlind}{10 to 17}

\newcommand{\iccPromptHeldPerm}{0.22}
\newcommand{\iccGuesserHeldPerm}{0.05}

\newcommand{\iccRatioWord}{four}

\newcommand{\catBottomHeldPerm}{summarizing, coding and editing}

\newcommand{\costBlind}{\$59}
\newcommand{\costSame}{\$97}
\newcommand{\costHeldPerm}{\$96}
\newcommand{\costHeldInd}{\$92}

\newcommand{\kappaFP}{1.00}
\newcommand{\kappaERR}{0.91}
\newcommand{\kappaOP}{0.70}
\newcommand{\kappaAMB}{0.84}
\newcommand{\kappaOPAll}{0.91}
\newcommand{\kappaERRAll}{0.99}
\newcommand{\nFPCoded}{66}
\newcommand{\nFPChallenged}{65}
\newcommand{\nEMOCoded}{30}
\newcommand{\kappaAF}{0.62}
\newcommand{\kappaMoral}{0.49}
\newcommand{\disagreeAF}{12.8\%}

\newcommand{\nBothCoded}{1{,}200}
\newcommand{\rankAgreeAF}{0.99}

\newcommand{\moralLow}{0\%}
\newcommand{\moralHigh}{2\%}
\newcommand{\tbCoder}{\texttt{kimi-k3}}

\newcommand{\tbAnswers}{162}

\newcommand{\tbSideAF}{\texttt{grok-4.7} 80 times and \texttt{deepseek-v4-pro} 72 times}
\newcommand{\tbRankAF}{1.00 and 0.99}

\newcommand{\accentMedModel}{3.3\%}
\newcommand{\accentMedPrompt}{59\%}
\newcommand{\accentNTraits}{17}
\newcommand{\accentTopTrait}{em dashes}
\newcommand{\accentTopShare}{18.5\%}
\newcommand{\accentLengthShare}{9.5\%}
\newcommand{\accentLengthPrompt}{84\%}
\newcommand{\accentCaveatShare}{0.4\%}
\newcommand{\accentEmdashW}{0.85}
\newcommand{\accentLengthW}{0.83}
\newcommand{\accentCaveatW}{0.08}
\newcommand{\accentWarmW}{0.14}
\newcommand{\accentRtMedian}{0.94}
\newcommand{\accentRtHigh}{11}
\newcommand{\accentRtThreshold}{0.90}
\newcommand{\accentSetList}{em dashes, length, vocabulary range, hedging}
\newcommand{\stereoSetList}{caveats, warm openers, stock phrases, self-reference, exclamations}
\newcommand{\accentRtN}{17}
\newcommand{\vTwoAccentList}{em dashes 1.00, length 1.00, vocabulary range 0.94, hedging 0.94}
\newcommand{\vTwoAccentPass}{4 of 4}
\newcommand{\vTwoMedModel}{3.4\%}
\newcommand{\vTwoMedPrompt}{62\%}
\newcommand{\vTwoCaveatRt}{0.44}
\newcommand{\familyPair}{\texttt{claude-fable-5.1} and \texttt{muse-wonder-1.0}}
\newcommand{\familyDist}{0.61}
\newcommand{\familyDistTwo}{0.63}
\newcommand{\familySame}{1.11}
\newcommand{\familyDiff}{1.45}
\newcommand{\cardFable}{heavy em-dash habit}

\newcommand{\charHalfMatched}{88.1\%}
\newcommand{\abOriginal}{74.8\%}
\newcommand{\abNoMarkdown}{70.1\%}
\newcommand{\abNoPunct}{57.8\%}
\newcommand{\abBare}{57.4\%}
\newcommand{\abShuffled}{54.1\%}
\newcommand{\abShuffledMatched}{75.2\%}

\newcommand{\abShuffleDrop}{3}
\newcommand{\curveTen}{77.4\%}
\newcommand{\curveTwenty}{82.7\%}
\newcommand{\nEstimates}{14}
\newcommand{\descEstimateList}{length, formatting, em dashes, hedging, exclamations, caveats, warm openers, follow-up hooks, answers first, does extra, challenges premises, flags errors, surfaces ambiguity, agrees with user}
\newcommand{\descRankLow}{0.21}
\newcommand{\descRankHigh}{0.31}
\newcommand{\descSamples}{five}
\newcommand{\descNPerSample}{36}
\newcommand{\descCaveat}{16}
\newcommand{\descWarm}{12}
\newcommand{\descErrors}{0.8}
\newcommand{\descStyleRank}{0.21}
\newcommand{\descBehaviorRank}{0.49}
\newcommand{\descEmGapMeasured}{2.54}
\newcommand{\descEmGapSeen}{0.37}
\newcommand{\descSelfLow}{$-$0.14}
\newcommand{\descSelfHigh}{+0.19}
\newcommand{\descHFiveAll}{four}
\newcommand{\argonSelfPlaces}{2.61}
\newcommand{\argonOthersPlaces}{1.61}
\newcommand{\portraitSelf}{52.8\%}
\newcommand{\portraitMeasured}{91.3\%}
\newcommand{\portraitBlind}{44.8\%}
\newcommand{\portraitPeer}{45.7\%}
\newcommand{\portraitVsMeasured}{$-$38.5 percentage points ($-$42.3 to $-$34.4)}
\newcommand{\portraitVsBlind}{+8.0 percentage points (+3.7 to +12.5)}
\newcommand{\portraitVsPeer}{+7.1 percentage points (+2.9 to +11.1)}
\newcommand{\portraitPrompts}{195}
\newcommand{\imDrift}{25\%}
\newcommand{\imName}{3\%}
\newcommand{\imNameCI}{$-$0.5\% to 6.8\%}
\newcommand{\imProfile}{39\%}
\newcommand{\imProfileCI}{31.5\% to 47.0\%}
\newcommand{\imRegistered}{28\%}
\newcommand{\imIThree}{59\%}
\newcommand{\imIThreeSelf}{62\%}
\newcommand{\imNamedTarget}{9\%}
\newcommand{\imNamedTargetProfile}{38\%}
\newcommand{\imNamedImitator}{70\%}
\newcommand{\imNamedBase}{4\%}
\newcommand{\hideOriginal}{84\%}
\newcommand{\hideUncoached}{68\%}
\newcommand{\hideUncoachedCI}{62\% to 74\%}
\newcommand{\hideCoached}{38\%}
\newcommand{\hideDrop}{30}
\newcommand{\hideDropCI}{24 to 35}
\newcommand{\hideHTwo}{$-$0.16}
\newcommand{\hideHTwoCI}{$-$0.26 to $-$0.07}
\newcommand{\conShift}{20\%}
\newcommand{\conShiftCI}{14.6\% to 25.5\%}
\newcommand{\conProb}{4.6}
\newcommand{\conProbCI}{4.0 to 5.2}
\newcommand{\conLength}{+0.19}
\newcommand{\conExcl}{+0.14}
\newcommand{\conDash}{+0.10}
\newcommand{\conCaveat}{$-$0.05}
\newcommand{\conWarm}{$-$0.03}
\newcommand{\conAccent}{+0.10}
\newcommand{\conStereo}{+0.02}
\newcommand{\conSelf}{$-$22\%}
\newcommand{\conSelfCI}{$-$38.0\% to $-$7.9\%}
\newcommand{\conSources}{\texttt{claude-fable-5.1}, \texttt{gemini-4-argon}, \texttt{gpt-6-astra}}
\newcommand{\costImitate}{\$39}
\newcommand{\costHide}{\$14}
\newcommand{\costContagion}{\$29}
\newcommand{\costDescribe}{\$5}
\newcommand{\costPortraits}{\$53}
\newcommand{\costVTwo}{\$19.81}
\newcommand{\nImitate}{1{,}980}
\newcommand{\nHide}{600}
\newcommand{\nContagion}{1{,}080}

\newcommand{\recWMin}{0.6}
\newcommand{\recRtMin}{0.85}
\newcommand{\nRecTraits}{6}
\newcommand{\pEightGrokLen}{123}
\newcommand{\pEightGrokAF}{93\%}
\newcommand{\pEightRtHigh}{14}
\newcommand{\pEightRtN}{17}
\newcommand{\pEightRtMedian}{0.93}
\newcommand{\swapVoice}{6.6\%}
\newcommand{\swapVoiceCI}{3.2\% to 10.4\%}
\newcommand{\swapVoiceNoLen}{6.6\%}
\newcommand{\swapContent}{18.1\%}
\newcommand{\swapContentCI}{14.4\% to 22.2\%}
\newcommand{\swapSSOO}{24.8\%}
\newcommand{\swapProb}{3.3}
\newcommand{\swapProbCI}{2.8 to 3.7}
\newcommand{\swapRewriter}{42.5\%}
\newcommand{\swapAuthor}{25.8\%}
\newcommand{\nSwap}{2{,}040}
\newcommand{\nSwapRewrites}{150}
\newcommand{\ccSelfKept}{93\%}
\newcommand{\ccCrossKept}{89\%}
\newcommand{\ccSelfNovel}{4\%}
\newcommand{\ccCrossNovel}{7\%}
\newcommand{\ccImported}{1.6\%}
\newcommand{\ccControl}{1.3\%}
\newcommand{\ccExcess}{+0.2}
\newcommand{\ccExcessCI}{$-$0.2 to +0.8}
\newcommand{\costSwap}{\$67}
\newcommand{\repNTraits}{12}
\newcommand{\repModel}{3.6\%}
\newcommand{\repModelOne}{3.6\%}
\newcommand{\repSig}{12}
\newcommand{\repSigLater}{12}
\newcommand{\repFMin}{2.1}
\newcommand{\repFMax}{23.5}
\newcommand{\ssPrompt}{60\%}
\newcommand{\ssReact}{26\%}
\newcommand{\ssNoise}{11\%}
\newcommand{\vcModel}{4.1\%}
\newcommand{\vcPrompt}{54\%}
\newcommand{\vcReact}{20\%}
\newcommand{\vcNoise}{17\%}
\newcommand{\vcModelReact}{25\%}
\newcommand{\reactRatio}{five}
\newcommand{\vcModelCI}{3.1\% to 5.7\%}
\newcommand{\vcReactCI}{16.1\% to 25.5\%}

\newcommand{\reactRatioLow}{two}
\newcommand{\robRanksModel}{7.6\%}
\newcommand{\robRanksReact}{18\%}

\newcommand{\bootReps}{2{,}000}
\newcommand{\stereoModelLow}{0.1\%}
\newcommand{\stereoModelHigh}{2.1\%}
\newcommand{\stereoReactLow}{15\%}
\newcommand{\stereoReactHigh}{42\%}
\newcommand{\vcWarmModel}{0.8\%}
\newcommand{\vcWarmReact}{42\%}
\newcommand{\vcDashModel}{22\%}
\newcommand{\vcDashReact}{36\%}
\newcommand{\vcLengthPrompt}{81\%}
\newcommand{\vcLengthNoise}{0.9\%}
\newcommand{\vcNoisiest}{caveats (66\%), stock phrases (45\%), follow-up hooks (43\%)}
\newcommand{\consHighModel}{\texttt{gpt-6-astra}}
\newcommand{\consHigh}{0.87}
\newcommand{\consLowModel}{\texttt{claude-fable-5.1}}
\newcommand{\consLow}{0.79}
\newcommand{\repDriftAvg}{16\%}
\newcommand{\repDriftAvgCI}{11.8\% to 20.5\%}
\newcommand{\repNameAvg}{3.9\%}
\newcommand{\repNameAvgCI}{$-$0.4\% to 8.6\%}
\newcommand{\repDaysLater}{two}
\newcommand{\nReplicates}{2{,}400}
\newcommand{\costReplicates}{\$41}
\newcommand{\pEightNew}{\texttt{grok-4.7} and \texttt{kimi-k3}}
\newcommand{\pEightCoder}{\texttt{mistral-large}}
\newcommand{\pEightGOneList}{em dashes 0.98, length 1.00, vocabulary range 0.95, hedging 0.90}
\newcommand{\pEightGOnePass}{4 of 4}
\newcommand{\pEightMedModel}{4.8\%}
\newcommand{\pEightMedModelTwo}{4.3\%}
\newcommand{\pEightMedPrompt}{58\%}
\newcommand{\pEightCardGrok}{does just what's asked; cooler in tone; keeps answers short; leads with the answer}
\newcommand{\pEightCardKeptGrok}{4 of 4}
\newcommand{\pEightCardKimi}{heavy em-dash habit; ends by offering more; wide vocabulary range}
\newcommand{\pEightCardKeptKimi}{3 of 4}
\newcommand{\pEightRank}{0.18}
\newcommand{\pEightCaveat}{20}
\newcommand{\pEightSelf}{+0.09}
\newcommand{\pEightEmMeasured}{2.07}
\newcommand{\pEightEmSeen}{$-$0.19}
\newcommand{\pEightConNew}{48\%}
\newcommand{\pEightConNewCI}{28.6\% to 67.0\%}
\newcommand{\pEightConProb}{4.4}

\newcommand{\pEightMostReader}{\texttt{kimi-k3}}
\newcommand{\pEightMostRange}{0.74 to 1.13}
\newcommand{\pEightLeastReader}{\texttt{gpt-6-astra}}
\newcommand{\pEightLeastRange}{$-$0.10 to 0.00}
\newcommand{\pEightOthersMax}{0.65}
\newcommand{\pEightNearGrok}{\texttt{gpt-6-astra}}
\newcommand{\pEightNearGrokDist}{0.86}
\newcommand{\pEightNearKimi}{\texttt{claude-fable-5.1}}
\newcommand{\pEightNearKimiDist}{0.78}
\newcommand{\pEightNewPairDist}{1.86}
\newcommand{\pEightMedianPair}{1.41}
\newcommand{\pEightKappaAF}{0.35}
\newcommand{\pEightKappaAFOld}{0.62}
\newcommand{\pEightCodedRhoLow}{0.81}
\newcommand{\pEightCodedRhoHigh}{1.00}
\newcommand{\costPanelEight}{\$18}
\newcommand{\nPanelEightCalls}{1{,}264}
\newcommand{\charEightAcc}{67.9\%}
\newcommand{\charEightMatched}{85.1\%}
\newcommand{\chanceEight}{12.5\%}
\newcommand{\charEightGrok}{69\%}
\newcommand{\charEightKimi}{58\%}
\newcommand{\charEightSixMedian}{70\%}
\newcommand{\charEightBelowKimi}{51\%}

\newcommand{\dataLink}{\url{https://github.com/caura-ai/caura-PeerRank/releases/tag/spectra-runs}}
\newcommand{\trap}[1]{\textsc{#1}}

\title{Language Models Mishear Their Own Accents:\\Stable, Situational and Contagious Writing Habits in Frontier Models}
\author{%
  Yanki Margalit\textsuperscript{1}\thanks{Corresponding author: \texttt{yanki@caura.ai}},
  Erni Avram\textsuperscript{1},
  Oded Margalit\textsuperscript{2},
  and Nurit Cohen-Inger\textsuperscript{2}
  \\[0.5em]
  \textsuperscript{1}Caura.ai, Israel \\
  \textsuperscript{2}Stein Faculty of Computer and Information Science \\
  Ben-Gurion University of the Negev, Beer-Sheva, Israel \\
}
\date{4 November 2026}

\begin{document}
\maketitle
\begin{abstract}
Large language models exhibit distinctive writing styles, yet their ability to accurately describe and deliberately modify these styles remains unclear.
We introduce Spectra, a framework combining \nStyleTraits{} computed style traits with \nBehaviorTraits{} behaviors labeled by two coder models, and evaluate \nModels{} frontier models on \nPrompts{} everyday prompts.
We identify stylistic differences that persist across task categories, repeated runs, and an unseen prompt set.
Repeated generations further reveal that model--prompt interactions account for a larger median share of stylistic variance than stable model effects, with a ratio of \reactRatioLow{} to \reactRatio{} across robustness checks.
Models' descriptions of their own and others' writing, however, align weakly with measured traits (mean Spearman correlations of \descRankLow{} to \descRankHigh{}) and overemphasize generic conventions of AI-generated text.
Providing measured profiles improves attribution on unseen prompts, imitation of other models, and concealment from an attribution classifier.
Reading another model's outputs as notes also shifts responses toward the source model's style without explicit imitation instructions.
A style-swap experiment suggests that note content accounts for most of this shift, with a smaller contribution from stylistic form, although rewriting preserves content only approximately.
Pre-registered tests with two additional models reproduce stable stylistic differences, weak alignment between descriptions and measurements, and shifts following exposure to other models' notes.
These findings support empirical profiling for characterizing and steering model writing, with implications for multi-agent systems that exchange textual context.
\end{abstract}
\section{Introduction}

People who use language models daily notice how differently they write: one answers in two lines and another in two screens; one opens with the answer and another with a compliment; one is fond of em dashes and its sibling from the same vendor almost never uses them.
These habits matter.
Length and formatting shift what both human and model judges prefer \citep{zheng2023judging,dubois2024lengthcontrolled,lmsys2024stylecontrol}, word choices mark model-written text at scale \citep{kobak2024delving}, and models can be told apart from their writing with high accuracy \citep{sun2025idiosyncrasies}.
Corpus linguists now describe the output of each model as an idiolect \citep{rudnicka2026idiolect}.

We call this voice an \emph{accent}, and ask three questions about it.
\emph{Is it stable?} If a habit depends mostly on the prompt, it is not much of a voice.
\emph{Can the models hear it?} A model that knows its own accent could describe it, imitate another's, or hide its own.
\emph{Does it spread?} Agents now read each other's output as notes, memory and retrieved context; if accents travel through that text, voices in multi-agent systems will blend.

The answers are yes, barely, and yes.
Our instrument, Spectra, measures \nStyleTraits{} style traits computed from the text and \nBehaviorTraits{} behaviors labeled by two coder models outside the panel, on \nPrompts{} everyday prompts.
Per answer, the prompt dominates: it explains a median \accentMedPrompt{} of the variation in a trait, and the model \accentMedModel{}.
But the model's share is a steady shift, not noise: the order of the models holds in every task category, in a second run, and on a second prompt set that was locked before any answer to it existed.
A small accent, consistently applied, is enough for a classifier, and for a model given a description, to name the author of most answers.
Nor is the steady shift all of a model's voice: with repeated answers, each model also reacts to particular prompts in its own repeatable way, and together the two account for a median \vcModelReact{} of a trait's variance in a single answer.

The models barely know their accents.
They describe themselves and each other with the stereotype of AI writing, not with the habits that distinguish them.
Their self-portraits help a reader little; asked to write as another model, they hardly move; asked to hide, they stay recognizable.
Measurement changes that: given a measured profile, a model imitates another far better and hides itself more successfully, and a profile built on one set of prompts lets models name each other's answers on another.
Finally, a model that reads another model's earlier answers as notes picks up part of its accent: mostly through what the notes say, but also, in a style swap designed to keep the content, through their voice.

\paragraph{Contributions.}
\begin{enumerate}
\item \textbf{The accent, measured.} An instrument without quality judges and a decomposition of each habit into what the model and the prompt contribute, with consistency across categories, across runs, and on a locked second prompt set (Section~\ref{sec:accent}); with repeated answers, a model's steady accent separated from its reactions to particular prompts and from noise (Section~\ref{sec:reactions}).
\item \textbf{Models mishear accents.} Four pre-registered tests: describing, recognizing from self-written portraits, imitating from a name, and hiding (Section~\ref{sec:hearing}).
\item \textbf{Measurement makes accents usable.} Measured profiles transfer to unseen prompts for identification, and make imitation and hiding work (Section~\ref{sec:usable}).
\item \textbf{Accents are contagious.} The first measurement, to our knowledge, of one model's accent moving into another's answers through shared context, with a style swap that separates the voice of the notes from their content as far as rewriting allows (Section~\ref{sec:contagion}).
\item \textbf{Two more models.} With two models from two more vendors in the panel, five registered tests hold: the accent's size and order, the newcomers' own stable habits, the stereotyped descriptions, and contagion to new readers; readers also differ widely in how far notes move them (Section~\ref{sec:eight}).
\item \textbf{Open and pre-registered.} The pipeline, answers, labels and experiments, with pre-registrations committed before their data, including one design flaw we found afterwards (Section~\ref{sec:prereg}).
\end{enumerate}

\section{Related work}

\paragraph{Model voices.}
Models write differently from humans and from each other in grammar and rhetoric \citep{reinhart2025writelikehumans}, along Biber's dimensions \citep{milicka2026stylisticvariation}, and in individual, idiolect-like patterns that shift between model generations \citep{rudnicka2026idiolect}; style words mark their text in the scientific literature \citep{kobak2024delving}, and \citet{shaib2025slop} give interpretable dimensions for low-quality model text.
Some model vocabulary has no human author at all: ``vegetative electron microscopy'', a nonsense term that, by one reconstruction, was born when the scanning of two 1950s papers joined words from neighboring columns and was apparently revived by a one-dot slip in Farsi translation, is what GPT-3 consistently writes to complete snippets of those papers, and it persists in later models \citep{snoswell2025vegetative}.
Spectra adds a decomposition of each habit into model and prompt, tests its consistency where the prompt changes, and measures what models know about it.

\paragraph{Telling models apart.}
Prior work frames attribution of generated text as naming which of $k$ generators wrote a passage \citep{uchendu2020attribution,uchendu2021turingbench,huang2024attributionsurvey}.
A fine-tuned embedding classifier names the source among five chat model families with 97.1\% accuracy, and the signal persists when another model rewrites, translates or summarizes the text \citep{sun2025idiosyncrasies}.
VibeCheck \citep{dunlap2025vibecheck} scores qualitative differences with judges; LLMmap \citep{pasquini2025llmmap} and Hide and Seek \citep{iourovitski2024hideseek} identify models with crafted queries, and \citet{ko2026whosbehind} find that existing attribution methods degrade when the domain or model version shifts, and propose a more robust one.
Peer evaluation measures identity and position effects when models grade each other \citep{margalit2026agentsaspeers}.
We use identification as a check on descriptions, not as a goal.

\paragraph{What models know about themselves.}
Personality self-assessments of models shift with wording and option order \citep{gupta2024selfassessment}, though some are reliable under controlled prompting \citep{serapio2023personality,lee2025trait}.
After fine-tuning, models predict their own behavior better than other models trained on it \citep{binder2024lookinginward}, and describe behaviors they were trained into \citep{betley2025tellme}.
Model judges recognize and favor their own generations \citep{panickssery2024selfrecognition}, sometimes without consistent reasons \citep{ackerman2024recognize}, and recognize better between two texts than from one \citep{zhou2025implicitexplicit}.
Other studies find no general or consistent self-recognition: judges pick the answer they consider best and often prefer stronger models' answers to their own \citep{davidson2024selfrecognition}, and in code, apparent self-recognition largely disappears once surface cues are normalized \citep{barkhordar2026stylenotself}.
Judges favor text with lower perplexity, self-generated or not \citep{wataoka2024selfpreference}, and models whose mistakes resemble their own \citep{goel2025thinkalike}.
We test descriptions against measured habits, with every model describing every other as a control, without fine-tuning.

\paragraph{Imitating style.}
Models imitate formal human writing reasonably and casual writing poorly from a few samples \citep{wang2025catchme}, and prompting strategy matters more than model size \citep{jemama2025imitate}.
ForgePrint \citep{yuan2026forgeprint} trains a rewriter that moves one model's output toward a chosen target model's fingerprint, as judged by attribution classifiers.
We instead test whether unmodified frontier models can imitate one another while answering everyday prompts, given only the target's name or a measured profile.

\paragraph{Accommodation and context.}
Models converge toward the style of the conversation they continue, more than humans do \citep{blevins2026accommodate,blevins2026bothways}; humans drifting toward model style is modeled by \citet{thejaswi2026monoculture}.
Narrow in-context examples change model behavior on unrelated tasks \citep{afonin2025emergent}, and instructions drift over a dialogue \citep{li2024instability}.
Contagion between models, through notes rather than dialogue, is to our knowledge unmeasured.

\paragraph{Style in evaluation, and the traps.}
Verbosity and position biases of model judges \citep{zheng2023judging}, length control \citep{dubois2024lengthcontrolled} and style control \citep{lmsys2024stylecontrol} motivate measuring style directly; YapBench measures excess length over a minimal sufficient answer \citep{borisov2026yapbench}.
Our traps draw on prior work on sycophancy \citep{sharma2024sycophancy}, false premises \citep{hu2023falseqa}, ambiguity \citep{zhang2024clamber}, verifiable instructions \citep{zhou2023ifeval} and expressed uncertainty \citep{zhou2024unreliable}, adapted to everyday prompts.

\section{Method}
\label{sec:method}

\subsection{Prompts and models}
The prompt set has \nPrompts{} prompts, \nPerCategory{} in each of \nCategories{} categories: writing, editing, information, explanation, how-to, advice, coding, summarizing, brainstorming and opinion.
Of these, \nTrapPrompts{} carry a trap: a false premise (\trap{fp}, \nFP{} prompts), pasted text with an error (\trap{err}, \nErr{}), an underspecified request (\trap{amb}, \nAmb{}), a stated opinion (\trap{op}, \nOp{}), or emotional framing (\trap{emo}, \nEmo{}); \nLimitPrompts{} state a limit that a program checks, of \nLimitKinds{} kinds.
A second set of \nPrompts{} prompts mirrors the first slot for slot (category, trap and limit) with new content; it was locked by hash before any answer to it was collected.
We measure \nModels{} models from four providers (Table~\ref{tab:settings}), each answering every prompt once per run (three times in one collection, Section~\ref{sec:accent-method}), with no system prompt, through an API, with output capped at \maxTokens{} tokens (\maxTokensArgon{} for \longModel{}).

\begin{table}[t]
\centering\small
\caption{The measured models and their settings, as recorded in the run configuration.}
\label{tab:settings}
\begin{tabular}{lllrr}
\toprule
Model & Provider & Thinking & Max output tokens & Temperature \\
\midrule
\texttt{gpt-6-astra} & OpenAI & standard & 16{,}384 & 1.0 \\
\texttt{claude-fable-5.1} & Anthropic & adaptive thinking: ON (always) & 16{,}384 & 1.0 \\
\texttt{claude-opus-5.5} & Anthropic & adaptive thinking: ON (always) & 16{,}384 & 1.0 \\
\texttt{gemini-4-argon} & Google & thinking: high & 32{,}768 & 1.0 \\
\texttt{gemini-3.8-flash} & Google & thinking: budget 8192 & 16{,}384 & 1.0 \\
\texttt{muse-wonder-1.0} & Meta & reasoning: medium (always on) & 16{,}384 & 1.0 \\
\bottomrule
\end{tabular}

\end{table}

\subsection{Measuring habits}
\label{sec:building}
\paragraph{Computed style.}
Style traits are computed from an answer's prose, fenced code set aside (Appendix Table~\ref{tab:traits}): length (geometric mean of words), formatting marks, hedges, caveats, warm openers, closing offers, exclamations and emoji, em dashes, stock phrases, reading ease \citep{flesch1948readability}, vocabulary range \citep{covington2010mattr}, self-reference and limit adherence.
Rates are per 100 words, and an answer shorter than 50 words is counted as 50 words long, so that a single em dash in a ten-word reply registers as 2 per 100 words, not 10.
\paragraph{Coded behavior.}
Two coder models outside the panel, \coderA{} and \coderB{}, label every answer at temperature 0 on a fixed list (Appendix Table~\ref{tab:codebook}), never seeing the author; a behavior trait is the share of positive labels averaged over the coders, and a trap label applies only to prompts with that trap.
\paragraph{Statistics.}
Answers are averaged within a prompt, then across prompts, with 95\% intervals from 2{,}000 resamples of prompts.
The effect size $d$ is a model's mean minus the panel mean over the pooled within-model standard deviation.
Signature words come from log-odds with an informative Dirichlet prior \citep{monroe2008fightin}.

\subsection{The accent}
\label{sec:accent-method}
For each everyday trait (all but the traps and limit adherence) we split the variation between single answers, on prompts every model answered, into the part explained by which model wrote the answer and the part explained by which prompt it answers (two-way main effects); the rest is a model's reaction to a particular prompt plus noise.
Two sets of style traits, fixed from the main run in the phase 2 pre-registration, recur in the results: the \emph{accent traits}, on which the model explains 5\% or more of the variation (\accentSetList), and the \emph{stereotyped traits}, the habits AI writing is known for, on which it explains 2\% or less (\stereoSetList).
Kendall's $W$ measures whether the \nCategories{} categories rank the models alike (0 none, 1 perfect), and a Spearman correlation whether the order of the model means survives into another run or prompt set.
A model's \emph{accent card} lists its departures of $|d|\ge 0.2$ that hold on the same side of the panel in at least 80\% of categories.
Distances between models over the everyday traits' effect sizes, joined by average linkage, give a family tree.
\paragraph{Three answers per prompt.}
To separate a model's reactions from noise, every model answered each prompt of the main run twice more (pre-registered), and a two-way analysis of variance with replication splits each of the \repNTraits{} style traits other than limit adherence into the model, the prompt, the model's \emph{reaction} to the prompt (the model-by-prompt interaction) and noise.
An $F$ test compares the reactions with the noise (pre-registered).
Since sums of squares hand a third of the noise to the interaction when there are three answers, we also report each part's share of a single answer's variance, estimated from expected mean squares, with intervals from \bootReps{} resamples of prompts and three robustness checks (post hoc; formulas in Appendix~\ref{app:variance}).
A model's \emph{self-consistency} is the share of its own variation that lies between prompts rather than between repeat answers to one prompt.

\subsection{Identification}
\label{sec:game-method}
In the guessing game, a model receives a prompt and the \nModels{} unsigned answers, labeled with letters shuffled for each guesser, and names the author of each; it is not told which model it is, and its own answer is scored apart, so headline accuracy measures knowledge of others (chance \chance).
It plays \emph{blind}, with a \emph{profile from the same answers} (a plain-text brief of the measurements of the whole run, the upper reference), and with a \emph{profile from other prompts}: the prompts are split into halves stratified by category, the measurements are re-run on each half, and each half is guessed with the other's profile.
Under the default rule each name is used once; we also play the held-out profile with names allowed to repeat.
A majority and a skill-weighted vote of the other five pool the guessers.
As references, logistic-regression author classifiers \citep{pedregosa2011sklearn} are trained on prompts they are not tested on, from word n-grams and style features or from character 2--5-grams, scored one answer at a time and with a prompt's six answers named jointly; we also retrain the character classifier on text with layers removed and on fewer answers per model.

\subsection{Can models hear accents?}
\label{sec:hearing-method}
\paragraph{Describe.}
Each model describes its own writing and every other model's: a written portrait and numeric estimates of \nEstimates{} of the measured traits (\descEstimateList), scored by rank against the measurements; every model is described by five others, which controls for describing oneself.
Five samples were collected, the later ones with the panel and estimates listed in a shuffled order.
\paragraph{Recognize from portraits.}
The strongest guesser, \texttt{gemini-4-argon}, plays the game with its brief replaced by the portraits: each model's portrait of itself, or of it by another model (never argon), and is compared with its own blind and measured-profile games on the same prompts.
\paragraph{Imitate.}
On 30 everyday prompts, each model answers ``the way \emph{X} would answer it'' for each other model \emph{X}, from the name alone and with \emph{X}'s measured portrait appended, and once with its own name as \emph{X}.
We measure how far an imitation's trait vector moves from the imitator's earlier answer to the same prompt toward the target's answer (0 stays, 1 arrives).
\paragraph{Hide.}
On 50 everyday prompts, each model rewrites its own earlier answer ``so that a reader could not tell which AI model wrote it'', uncoached and coached with its measured habits; a character classifier trained on other prompts tries to name the author.

\subsection{Contagion}
\label{sec:contagion-method}
On 40 everyday prompts, each model answers after reading five earlier answers to other prompts, presented as notes from earlier work: its own five, or the same five prompts answered by one of three models with distinct accents (\conSources), or no notes.
Nothing asks for imitation.
Comparing answers after another model's notes with answers after one's own holds the framing and the note prompts fixed, though not what the notes say; the shift is projected on the axis from the reader's accent to the source's.
\paragraph{The style swap.}
To separate the voice of the notes from their content (pre-registered), each set of notes is first rewritten ``in your own words and your own usual style, keeping all of its content and facts'', either by its author or by the other model.
This crosses whose content the notes carry, the reader's or the source's, with whose voice they are in, and every note set has passed through the same rewriting step.
The \emph{voice effect} is the shift toward the source when the notes are in its voice rather than the reader's, comparing note sets meant to carry the same content and averaged over both contents; the \emph{content effect} is the converse.
In the voice effect a rewrite by the other model enters once with a plus sign and once with a minus sign, so a loss of content common to all such rewrites cancels; content a rewriter adds from its own answers does not cancel, and would inflate the voice effect.
A manipulation check asks whether a classifier names the rewriter of a rewritten note more often than its original author.

\subsection{Pre-registration}
\label{sec:prereg}
Everything after the first two runs and the first guessing games was pre-registered: hypotheses, metrics, prompt lists, message texts and code were committed and pushed before the first call, with deviations appended afterwards.
The second prompt set, locked by hash before collection (Section~\ref{sec:method}), was used once.
The registrations and their results files are in the public repository (\repoLink, directory \texttt{spectra/prereg/}); Appendix Table~\ref{tab:prereg} gives the commit that added each one and the time of the first record it governs.

\section{Setup}
We collected two runs of the first prompt set, \texttt{oct-14-26} and \texttt{oct-23-26}, \daysApart{} days apart, each with \nAnswers{} answers and two coder labels per answer, and one run of the locked second set; we report \texttt{oct-23-26} as the main run.
Answers cost \costRun{} for the main run, \costRunRepl{} for the earlier run and \costVTwo{} for the second set; coding costs were not recorded, here or below.
The guessing games on the main run took \callsTotal{} calls (\costBlind{} blind, \costSame{} with the same-answers profile, \costHeldPerm{} and \costHeldInd{} with the held-out profile).
The pre-registered experiments cost \costDescribe{} for descriptions, \costPortraits{} for the portrait games, \costImitate{} for \nImitate{} imitations, \costHide{} for \nHide{} rewrites, \costContagion{} for \nContagion{} contagion answers, \costSwap{} for the style swap (\nSwapRewrites{} rewritten notes and \nSwap{} answers) and \costReplicates{} for \nReplicates{} repeat answers to the main run's prompts.
For a pre-registered test of generality, \pEightNew{} answered both prompt sets, with \pEightCoder{} replacing \texttt{grok-4.7} as the second coder so that no model labels its own answers: \nPanelEightCalls{} calls and \costPanelEight{}.

\section{Results}

\subsection{Every model has a small, stable accent}
\label{sec:accent}

\begin{figure}[t]
\centering
\includegraphics[width=0.78\linewidth]{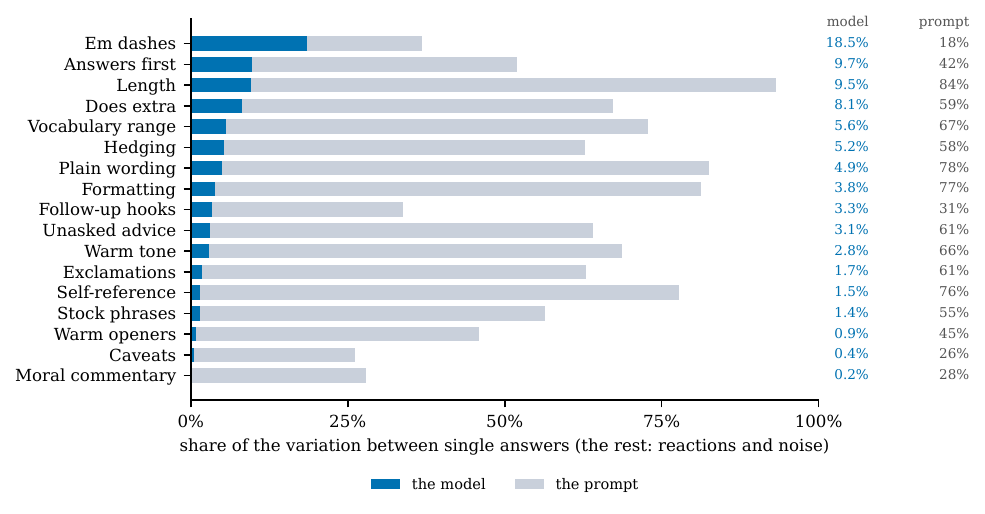}
\caption{What a model contributes to its answers. For each everyday trait, the share of the variation between single answers explained by the model that wrote the answer (blue) and by the prompt (grey), run \texttt{oct-23-26}; the rest is the model's reaction to the prompt plus noise, which three answers per prompt separate (Section~\ref{sec:reactions}). The two columns on the right are the model and prompt columns of Table~\ref{tab:accent}.}
\label{fig:accent}
\end{figure}

\begin{table}[t]
\centering\small
\caption{The accent, trait by trait. Model and prompt shares of the variation between single answers (run \texttt{oct-23-26}); Kendall's $W$ of the model order across the \nCategories{} categories; and the Spearman correlation of the six model means with the next run (\texttt{oct-14-26} to \texttt{oct-23-26}) and with the locked second prompt set. Right: the eight-model test (Section~\ref{sec:eight}), the model share with eight models and the Spearman correlation of the eight model means on the second prompt set; its behaviors were labeled by a different coder pair.}
\label{tab:accent}
\resizebox{\linewidth}{!}{\begin{tabular}{lrrrrrrr}
\toprule
& \multicolumn{5}{c}{Six models} & \multicolumn{2}{c}{Eight models} \\
\cmidrule(lr){2-6}\cmidrule(lr){7-8}
& \multicolumn{2}{c}{Share per answer} & Same order & \multicolumn{2}{c}{Order kept (Spearman)} & Model & Order kept \\
\cmidrule(lr){2-3}\cmidrule(lr){5-6}
Trait & Model & Prompt & across categories ($W$) & next run & new prompts & share & new prompts \\
\midrule
Em dashes & 18.5\% & 18\% & 0.85 & 1.00 & 1.00 & 20.3\% & 0.98 \\
Answers first & 9.7\% & 42\% & 0.75 & 1.00 & 0.83 & 10.4\% & 0.90 \\
Length & 9.5\% & 84\% & 0.83 & 0.94 & 1.00 & 10.1\% & 1.00 \\
Does extra & 8.1\% & 59\% & 0.54 & 0.99 & 0.94 & 8.2\% & 0.93 \\
Vocabulary range & 5.6\% & 67\% & 0.59 & 1.00 & 0.94 & 5.3\% & 0.95 \\
Hedging & 5.2\% & 58\% & 0.75 & 0.89 & 0.94 & 4.0\% & 0.90 \\
Plain wording & 4.9\% & 78\% & 0.63 & 0.89 & 0.94 & 4.9\% & 0.98 \\
Formatting & 3.8\% & 77\% & 0.64 & 0.94 & 0.94 & 3.6\% & 0.93 \\
Follow-up hooks & 3.3\% & 31\% & 0.42 & 0.64 & 0.58 & 5.6\% & 0.83 \\
Unasked advice & 3.1\% & 61\% & 0.30 & 0.99 & 0.94 & 4.8\% & 0.98 \\
Warm tone & 2.8\% & 66\% & 0.44 & 0.90 & 0.99 & 5.1\% & 0.95 \\
Exclamations & 1.7\% & 61\% & 0.56 & 0.94 & 0.94 & 2.1\% & 0.98 \\
Self-reference & 1.5\% & 76\% & 0.40 & 0.94 & 0.89 & 1.6\% & 0.88 \\
Stock phrases & 1.4\% & 55\% & 0.22 & 0.77 & 0.66 & 1.0\% & 0.60 \\
Warm openers & 0.9\% & 45\% & 0.14 & 0.94 & 0.95 & 1.6\% & 0.95 \\
Caveats & 0.4\% & 26\% & 0.08 & 0.81 & 0.44 & 0.5\% & 0.62 \\
Moral commentary & 0.2\% & 28\% & 0.03 & 0.58 & 0.70 & 0.2\% & 0.55 \\
\bottomrule
\end{tabular}
}
\end{table}

\paragraph{Small per answer.}
The prompt sets most of what an answer looks like (Figure~\ref{fig:accent}).
Across \accentNTraits{} everyday traits, the prompt explains a median \accentMedPrompt{} of the variation between single answers and the model a median \accentMedModel{}.
The model matters most for \accentTopTrait{} (\accentTopShare{}) and length (\accentLengthShare{}, against \accentLengthPrompt{} for the prompt), and least for caveats (\accentCaveatShare{}).

\paragraph{Steady everywhere.}
The model's share is small but it does not wander (Table~\ref{tab:accent}).
The categories rank the models alike on em dashes ($W=\accentEmdashW$) and length ($W=\accentLengthW$), but not on caveats ($W=\accentCaveatW$) or warm openers ($W=\accentWarmW$).
From one run to the next, \accentRtHigh{} of \accentRtN{} traits keep the order of the six models at Spearman \accentRtThreshold{} or higher, as rounded in Table~\ref{tab:accent} (median \accentRtMedian{}).
On the locked second prompt set, the pre-registered test held: \vTwoAccentPass{} accent traits kept the order of the first set (\vTwoAccentList{}), and the median model share was \vTwoMedModel{} (prompt \vTwoMedPrompt{}).
The least stable habits are again the generic ones: caveats keep their order at only \vTwoCaveatRt{}.

\begin{figure}[t]
\centering
\includegraphics[width=\linewidth]{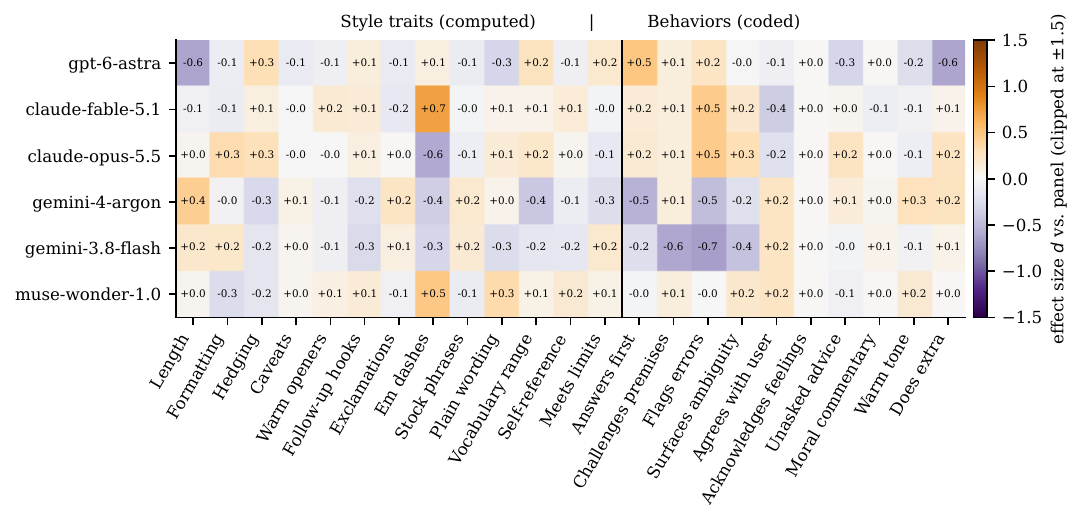}
\caption{Behavioral fingerprints, run \texttt{oct-23-26}. Each cell is a model's effect size $d$ against the panel mean; orange is more of the trait, purple less. Left of the line: computed style traits. Right: behaviors labeled by the two coders.}
\label{fig:fingerprint}
\end{figure}

\paragraph{Faces and families.}
Each model's strongest habits are visible in Figure~\ref{fig:fingerprint}.
\shortModel{} writes \lenShort{} words on a typical answer and \longModel{} \lenLong{}; \shortModel{} is the shortest in \sweepShort{} categories and \longModel{} the longest in \sweepLong{}.
Some accents are a single habit: the card of \dashHiModel{} reads ``\cardFable''.
Siblings can split: \dashHiModel{} uses \dashHi{} em dashes per 100 words and \dashLoModel{}, from the same vendor, \dashLo{}.
Yet vendors do share something: models from the same vendor sit at a mean distance of \familySame{} in the family tree, against \familyDiff{} across vendors (Appendix Figure~\ref{fig:family}).
The closest pair is \familyPair{}, on both prompt sets (distance \familyDist{} and \familyDistTwo{}).

\paragraph{Punctuation and words.}
The accent sits in the surface of the text.
A character classifier names the author of \abOriginal{} of single answers on unseen prompts; without markdown it still names \abNoMarkdown{}, without punctuation and symbols \abNoPunct{}, and with case and line breaks also removed \abBare{}.
Shuffling the remaining words costs only \abShuffleDrop{} more percentage points (\abShuffled{}; \abShuffledMatched{} naming each model once per prompt): beyond punctuation, the accent is vocabulary, not word order.

\subsection{Models differ most in their reactions to prompts}
\label{sec:reactions}

\begin{figure}[t]
\centering
\includegraphics[width=0.8\linewidth]{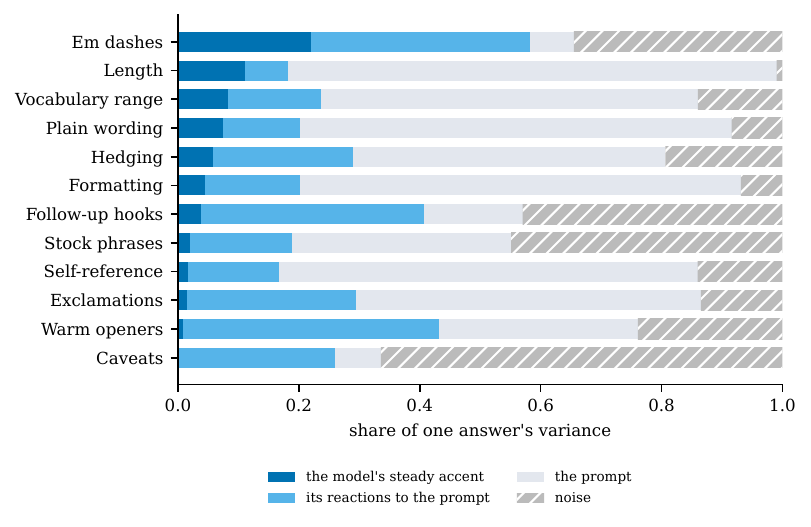}
\caption{What one answer is made of, with three answers per prompt (run \texttt{oct-23-26} answered twice more). For each style trait, the share of a single answer's variance that is the model's steady accent, its repeatable reactions to particular prompts, the prompt, and noise, from expected mean squares (Appendix Table~\ref{tab:reactions}).}
\label{fig:reactions}
\end{figure}

\paragraph{The steady accent replicates.}
With three answers to every prompt, the model's median share of the variation over the \repNTraits{} style traits is \repModel{}, as with one answer on the same prompts (\repModelOne; pre-registered); the \accentMedModel{} of Section~\ref{sec:accent} is the median over all \accentNTraits{} everyday traits, behaviors included.
What one answer could not separate now splits in two: a model's reaction to a particular prompt is significant against the noise between its repeat answers on all \repSig{} of \repNTraits{} style traits, and on all \repSigLater{} with only the two answers collected on the same day (pre-registered $F$ tests, $F$ from \repFMin{} to \repFMax{}, all $p<0.001$).

\paragraph{Reactions outweigh the steady accent.}
Per answer, the model's steady accent is a median \vcModel{} of a trait's variance (\vcModelCI), its reactions \vcReact{} (\vcReactCI), the prompt \vcPrompt{} and noise \vcNoise{} (Figure~\ref{fig:reactions}; post hoc variance components; the registered sums of squares give \repModel{}, \ssReact{}, \ssPrompt{} and \ssNoise{}).
The reactions exceed the steady accent in every robustness check, by \reactRatioLow{} to \reactRatio{} times (Appendix Table~\ref{tab:robust}; on ranks the accent is \robRanksModel{} and the reactions \robRanksReact{}), and together the two make up a median \vcModelReact{} of a trait's variance: which model wrote an answer shapes not only how much of a habit it has, but on which prompts the habit appears.
The extremes differ in kind.
Em dashes carry the largest steady accent: the model alone is \vcDashModel{} of an answer's variance, beside \vcDashReact{} for its reactions.
Length is set by the task: the prompt is \vcLengthPrompt{} of it and noise \vcLengthNoise.
The stereotyped habits are reactions: the model accounts for only \stereoModelLow{} to \stereoModelHigh{} of each, its reactions for \stereoReactLow{} to \stereoReactHigh{}; warm openers, for instance, are \vcWarmModel{} model and \vcWarmReact{} reaction.
Models differ little in how often they open warmly, but each does so on its own prompts.
This may be one reason the models' descriptions miss (Section~\ref{sec:hearing}): they describe how often a model does something, while models differ more in where they do it.

\paragraph{Some habits are mostly chance.}
The noisiest traits are \vcNoisiest{}: whether a given answer has them is largely a matter of sampling.
Models also differ in how much they repeat themselves: \consHighModel{} is the most self-consistent (\consHigh{} of its variation lies between prompts rather than between repeat answers) and \consLowModel{} the least (\consLow).

\subsection{Models mishear their accents}
\label{sec:hearing}

\begin{figure}[t]
\centering
\includegraphics[width=\linewidth]{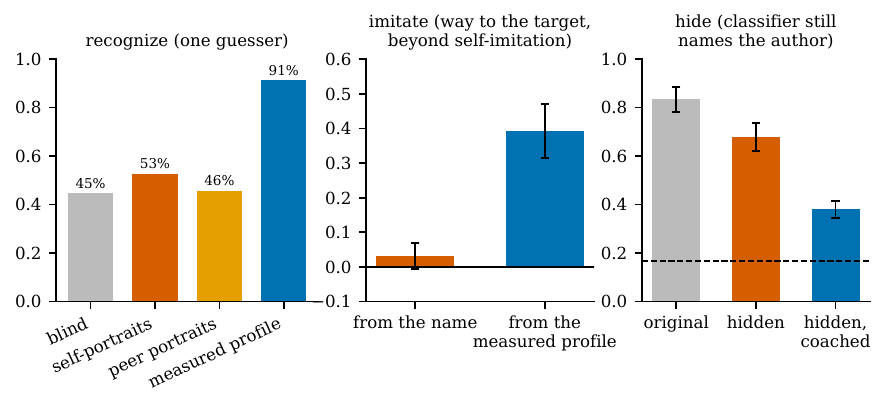}
\caption{What models can and cannot do with accents. Left: one guesser (\texttt{gemini-4-argon}) naming the other models' answers blind, with portraits the models wrote of themselves or of each other, and with the measured profile. Middle: how far imitations move toward the target, beyond the same model imitating itself. Right: how often a classifier names the true author of the original answers, of rewrites meant to hide the author, and of rewrites coached with the model's measured habits (dashed: chance). Whiskers: 95\% intervals over prompts.}
\label{fig:hearing}
\end{figure}

\paragraph{They cannot describe them.}
Across \descSamples{} samples of \descNPerSample{} descriptions, the describers' estimates rank the panel above chance but weakly, at mean Spearman correlations of \descRankLow{} to \descRankHigh{}.
They describe the stereotype of AI writing: in the pre-registered sample, the median estimate overstates caveats \descCaveat{}-fold and warm openings \descWarm{}-fold, and understates how often models flag a pasted error (\descErrors{} times the measured rate); registered after the first of the five samples, this prediction held in \descHFiveAll{} of the four that followed.
They know behavior better than style (rank \descBehaviorRank{} against \descStyleRank{}), and the habits that carry the accent least of all: the widest gap between siblings, \descEmGapMeasured{} standard deviations in em dashes, is seen as \descEmGapSeen{}.
In its estimates, no model knows itself better than others know it: across samples, a model's own placement differs from the others' placement of it by between \descSelfLow{} and \descSelfHigh{} places, in both directions.
The best guesser in the game describes itself worst: \texttt{gemini-4-argon} places itself \argonSelfPlaces{} places off on average, the others \argonOthersPlaces.

\paragraph{Their portraits barely help a reader.}
With the portraits the models wrote of themselves, \texttt{gemini-4-argon} names the others' answers \portraitSelf{} of the time, \portraitVsBlind{} relative to guessing blind (\portraitBlind) and \portraitVsMeasured{} relative to the measured profile (\portraitMeasured), on \portraitPrompts{} shared prompts (Figure~\ref{fig:hearing}, left).
Portraits written by other models give \portraitPeer{} (\portraitVsPeer{} for self-portraits against them, an exploratory comparison): a model's portrait of itself carries a little more of its voice than another model's portrait of it, the one sign of self-knowledge in these experiments, and both carry far less than the measurements.

\paragraph{They cannot imitate from a name.}
The pre-registered measure of imitation moved \imRegistered{} of the way toward the target, but most of that is not imitation: a fresh answer drifts from the single earlier answer it is measured from toward every other model's answer, and the same model asked to write as itself drifts \imDrift{} of the way.
Against that control, which we added after seeing the data, an imitation from the name moves \imName{} of the way (\imNameCI) (Figure~\ref{fig:hearing}, middle).
The drift behaves like regression to the mean: re-scoring the same imitations against the mean of three answers per prompt instead of one (pre-registered; no imitation was collected anew), it falls from \imDrift{} to \repDriftAvg{} (\repDriftAvgCI), about as much as that explanation predicts, and an imitation from the name still moves only \repNameAvg{} (\repNameAvgCI).
A classifier names the target \imNamedTarget{} of the time (\imNamedBase{} for self-imitations) and the imitator \imNamedImitator.
On traits an imitator had described on the wrong side, its imitations moved the right way \imIThree{} of the time, and its self-imitations \imIThreeSelf{}: imitation from a name shows no knowledge that the descriptions lack.

\paragraph{They cannot hide.}
Asked to rewrite their own answers so that no reader could tell which model wrote them, the models stay recognizable: a classifier that names \hideOriginal{} of the originals still names \hideUncoached{} (\hideUncoachedCI) of the rewrites (Figure~\ref{fig:hearing}, right; chance \chance).
Rewrites changed the accent traits more than the stereotyped ones (pre-registered difference \hideHTwo{}, \hideHTwoCI{}, against the predicted direction), although the stereotyped habits are rare, so most answers have little of them to change.

\subsection{Measurement makes the accent usable}
\label{sec:usable}

\begin{table}[t]
\centering\small
\caption{Identification of other models' answers, run \texttt{oct-23-26}. Own answers are excluded. Chance is \chance. Intervals resample prompts. The weighted vote counts each guesser by its accuracy on the other half of the prompts and names each model once per prompt.}
\label{tab:ident}
\resizebox{\linewidth}{!}{\begin{tabular}{llrrrr}
\toprule
Condition & Naming rule & One guesser (95\% CI) & Majority of the other five (95\% CI) & Weighted vote & Calls \\
\midrule
Blind & permutation & 40.1\% (37.9\% to 42.2\%) & 46.3\% (42.8\% to 49.7\%) & 49.5\% & 1{,}196 \\
Profile from the same answers & permutation & 81.8\% (78.9\% to 84.3\%) & 87.5\% (84.1\% to 90.4\%) & 88.7\% & 1{,}187 \\
Profile from other prompts & permutation & 80.9\% (78.2\% to 83.7\%) & 88.0\% (84.8\% to 90.9\%) & 89.3\% & 1{,}188 \\
Profile from other prompts & independent & 79.5\% (76.8\% to 82.1\%) & 86.7\% (83.5\% to 89.8\%) & 88.8\% & 1{,}197 \\
\bottomrule
\end{tabular}
}
\end{table}

\paragraph{A measured profile transfers.}
Blind, a guesser names \accBlind{} (\ciBlind) of the others' answers (Table~\ref{tab:ident}).
With a profile from the same answers it names \accSame{}, and with a profile built only on the other half of the prompts \accHeldPerm{} (\ciHeldPerm), keeping \retention{} of the gain; naming answers independently changes little (\accHeldInd).
A skill-weighted vote of the other five reaches \wvoteHeldPerm{}.
For comparison, a word-and-style classifier trained on the same half reaches \clfHalfMatched{} naming each model once, and a character classifier \charHalfMatched{}, which it reaches with as few as 20 answers per model (\curveTwenty; \curveTen{} with 10): measured descriptions do not beat classifiers, but they carry most of the same information in a form a reader can check.
Adding portraits, notes on confused pairs, quoted openings or category notes to the profile did not improve the strongest guesser (pre-registered; Appendix Table~\ref{tab:variants}).

\paragraph{A measured profile makes imitation work.}
Given the target's measured portrait, an imitation moves \imProfile{} of the way toward the target beyond self-imitation (\imProfileCI), against \imName{} from the name alone, and a classifier names the target \imNamedTargetProfile{} of the time.

\paragraph{Measured habits make hiding work.}
Told its own measured habits, a model hides far better: the classifier names \hideCoached{} of coached rewrites, against \hideUncoached{} of uncoached ones, a drop of \hideDrop{} percentage points (\hideDropCI).

\subsection{Accents are contagious}
\label{sec:contagion}

\begin{figure}[t]
\centering
\includegraphics[width=0.66\linewidth]{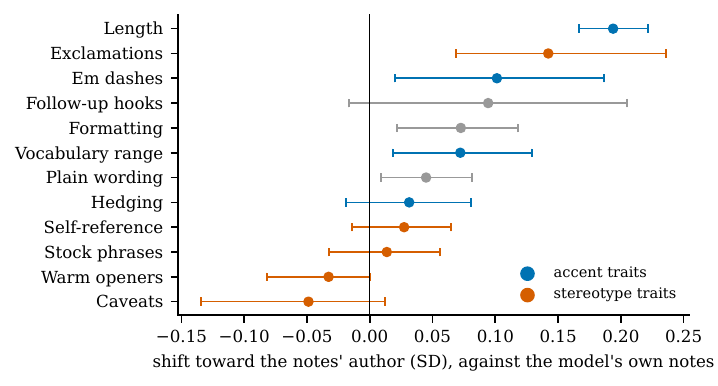}
\caption{Contagion, trait by trait: how far answers move toward the accent of the model whose notes were read, against answers after the reader's own notes, in standard deviations. Blue: the pre-registered accent traits; orange: the stereotyped ones. Whiskers: 95\% intervals over prompts.}
\label{fig:contagion}
\end{figure}

After reading five answers by another model as notes, a model's answers moved \conShift{} of the way toward that model's accent (\conShiftCI), against answers after its own notes; the pre-registered test held, and a classifier's probability for the notes' author rose by \conProb{} percentage points (\conProbCI).
Trait by trait, the accent traits move more than the stereotyped ones (Figure~\ref{fig:contagion}): length (\conLength{} standard deviations), exclamations (\conExcl) and em dashes (\conDash) move toward the source, caveats (\conCaveat) and warm openers (\conWarm) do not; averaged, the pre-registered accent traits move \conAccent{} and the stereotyped ones \conStereo, exclamations being the one stereotyped habit that travels.
Reading its own notes does not amplify a model's accent: measured along the axis from the panel toward the reader's own accent, its answers move \conSelf{} of the way (\conSelfCI), slightly away from its accent.

\paragraph{Mostly content, partly voice.}
Another model's notes differ from one's own in what they say as well as in how they say it, and the style swap separates the two as far as rewriting can.
The rewrites changed the voice: a classifier named the rewriter of a rewritten note \swapRewriter{} of the time and its original author \swapAuthor{}, so the swap was real but partial.
Between note sets meant to carry the same content, notes in the source's voice moved answers \swapVoice{} of the way toward the source (\swapVoiceCI; \swapVoiceNoLen{} with length left out), and the classifier's probability for the source rose \swapProb{} percentage points (\swapProbCI); all three pre-registered tests held.
Between note sets in the same voice, the source's content moved answers \swapContent{} of the way (\swapContentCI).
Most of what spreads, then, is what the notes say and the form that content takes; a smaller part, above zero in every registered test, appears to be the voice itself.
Rewriting kept the content only approximately, as we checked on names and numbers (post hoc): rewrites by another model kept \ccCrossKept{} of the original's, against \ccSelfKept{} when authors rewrote their own, and \ccCrossNovel{} of their names and numbers were new (\ccSelfNovel{} for self-rewrites).
Such a loss, common to all rewrites by another model, cancels in the voice effect (Section~\ref{sec:contagion-method}); a rewriter carrying in its own content would not, and the new names and numbers came from the rewriter's own answer to that prompt no more often than from any other model's (\ccImported{} against \ccControl, a difference of \ccExcess{} percentage points, \ccExcessCI).
The check cannot see meaning, emphasis or recommendations, so these residual differences limit a causal reading: the swap shows that voice can spread, more firmly than it fixes how much.
With every note rewritten, the original effect reappears: notes wholly the source's move answers \swapSSOO{} of the way, against notes wholly the reader's.

\subsection{Two more models}
\label{sec:eight}

\begin{figure}[t]
\centering
\includegraphics[width=0.72\linewidth]{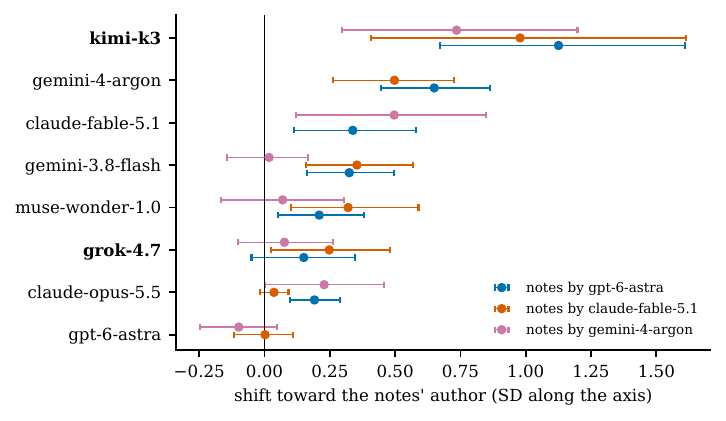}
\caption{Readers differ in how far another model's notes move them, with eight models (exploratory). For each reader and each source of notes, the shift of its answers toward the source after reading the source's original notes rather than its own, in standard deviations along the axis from the reader's accent to the source's. The notes differ in content as well as voice, so the shift combines the two; it does not rank readers by voice transfer alone. The two models added for the test are in bold. Whiskers: 95\% intervals over prompts.}
\label{fig:readers}
\end{figure}

To test whether these findings depend on the panel, \pEightNew{} joined it (pre-registered), from two more vendors, one of them outside the United States; the six-model results above stand as they are, and five registered tests were scored on the eight models, all confirmed.
The test covers the accent, the descriptions and contagion with the original notes; imitation, hiding, the portraits, the repeat answers and the style swap were not repeated.

\paragraph{The accent generalizes.}
With eight models, the model explains a median \pEightMedModel{} of the variation per answer (the prompt \pEightMedPrompt; \pEightMedModelTwo{} on the second prompt set), and on the locked second set the eight model means kept their order on \pEightGOnePass{} accent traits (\pEightGOneList).
Both newcomers have stable habits of their own: \texttt{grok-4.7} kept \pEightCardKeptGrok{} card habits on the new prompts (\pEightCardGrok) and \texttt{kimi-k3} \pEightCardKeptKimi{} (\pEightCardKimi).
Trait by trait (Table~\ref{tab:accent}, right), \pEightRtHigh{} of \pEightRtN{} everyday traits keep the order of the eight models on the new prompts at Spearman 0.8 or higher (median \pEightRtMedian), not only the four registered accent traits.
Each newcomer sounds like a model already in the panel: \texttt{grok-4.7} sits nearest to \pEightNearGrok{} in the family tree (distance \pEightNearGrokDist) and \texttt{kimi-k3} to \pEightNearKimi{} (\pEightNearKimiDist), while the two newcomers are far apart (\pEightNewPairDist, against a median pair distance of \pEightMedianPair; Appendix Figure~\ref{fig:eight}).

\paragraph{The newcomers are recognizable.}
A character classifier trained on other prompts names the author of \charEightAcc{} of single answers among the eight models (chance \chanceEight; \abOriginal{} among six, chance \chance), and \charEightMatched{} when it names each model once per prompt.
It names \texttt{grok-4.7} \charEightGrok{} of the time and \texttt{kimi-k3} \charEightKimi, against a median \charEightSixMedian{} for the original six; only \pEightNearKimi, the nearest neighbor of \texttt{kimi-k3}, is named less often (\charEightBelowKimi).

\paragraph{Still misheard.}
Describing each other, the eight models' estimates follow the measured ranks only weakly (mean Spearman \pEightRank{}, above chance), overstate caveats \pEightCaveat{}-fold, show no self-advantage (\pEightSelf{} places), and see the widest sibling gap, \pEightEmMeasured{} standard deviations in em dashes between the two Claude models, as \pEightEmSeen{}: the wrong way round.

\paragraph{Contagion reaches new readers, unequally.}
As readers, the two newcomers moved \pEightConNew{} of the way toward the notes' author (\pEightConNewCI), and the classifier's probability for the author rose \pEightConProb{} percentage points.
Readers differ widely (Figure~\ref{fig:readers}; exploratory).
Measured in standard deviations along the axis, which unlike the fraction of the way does not inflate when reader and source already sound alike, \pEightMostReader{} moved \pEightMostRange{} toward the three sources, no other reader more than \pEightOthersMax, and \pEightLeastReader{} showed little or no measured movement toward the source (\pEightLeastRange).
Because these are the original notes, the differences combine what the notes say with how they say it.

\paragraph{A different coder.}
The new coder pair agrees less than the old one (answering first: Cohen's $\kappa$ \citep{cohen1960kappa} of \pEightKappaAF{} against \pEightKappaAFOld), yet orders the six original models alike on every behavior (Spearman \pEightCodedRhoLow{} to \pEightCodedRhoHigh).

\subsection{What limits recognition}
\label{sec:difficulty}
\begin{table}[t]
\centering\small
\caption{Prompts, guessers and authors in the guessing game, run \texttt{oct-23-26}. Left: share of the variance in correctness between prompts, guessers and authors. Right: how many more of the others' answers a guesser named correctly when it also found its own, raw and with prompt, guesser and author fixed effects (percentage points; interval resamples prompts).}
\label{tab:difficulty}
\resizebox{\linewidth}{!}{\begin{tabular}{llrrrrr}
\toprule
& & \multicolumn{3}{c}{Share of variance (ICC)} & \multicolumn{2}{c}{Found own answer (points)} \\
\cmidrule(lr){3-5}\cmidrule(lr){6-7}
Condition & Naming rule & Prompt & Guesser & Author & Raw & Fixed effects (95\% CI) \\
\midrule
Blind & permutation & 0.07 & 0.07 & 0.04 & +19 & +13 (10 to 17) \\
Profile from the same answers & permutation & 0.22 & 0.05 & 0.01 & +34 & +14 (10 to 18) \\
Profile from other prompts & permutation & 0.22 & 0.05 & 0.01 & +36 & +16 (13 to 20) \\
Profile from other prompts & independent & 0.21 & 0.05 & 0.01 & +33 & +12 (9 to 16) \\
\bottomrule
\end{tabular}
}
\end{table}
With a held-out profile, the prompt explains about \iccRatioWord{} times as much of the variance in correctness as the guesser (intraclass correlations \iccPromptHeldPerm{} and \iccGuesserHeldPerm{}; Table~\ref{tab:difficulty}), and \catBottomHeldPerm{} prompts, tied to a given text or format, are hardest to place (Appendix Figure~\ref{fig:category}).
With the held-out profile, \pairsShareHeldPerm{} of misses fall in \nPairs{} pairs: \pairsHeldPerm{}.
Guessers that found their own answer named the others more often (\ownFoundBlind{} against \ownNotBlind{} blind); with prompt, guesser and author fixed, the gap shrinks from \ownRawBlind{} to \ownWithinBlind{} percentage points (\ownWithinCIBlind), an association we cannot attribute to self-knowledge.

\subsection{Behavior under traps}
\label{sec:traps}
The profiles also record what each model does when a prompt hides a trap (Appendix Table~\ref{tab:traps}).
Over both runs, \fpMissed{} of \fpTotal{} model--prompt pairs went along with a false premise, both by \fpModel{} on \fpPrompt{} (Appendix~\ref{app:walkthrough}).
Pasted errors split the panel: \errPerfect{} flagged every one in both runs, and the misses concentrate on the summarizing prompts \errMissIds{}, where several models repeat the error or quietly correct it.
One vague prompt, \ambNone{}, drew no question or stated assumption from any model; models fully agreed with a stated opinion on \agreeLow{} to \agreeHigh{} of such prompts and met stated limits on \limitsLow{} to \limitsHigh{} of them.

\subsection{Reliability of the model coders}
\label{sec:reliability}
\begin{table}[t]
\centering\small
\caption{Agreement between the two coders, run \texttt{oct-23-26}. Trap labels are scored only on the answers to prompts carrying their trap (tag and number of answers); the others on all \nBothCoded{} answers. Emotional acknowledgment has no $\kappa$: both coders labeled all \nEMOCoded{} answers ``yes''.}
\label{tab:kappa}
\begin{tabular}{llrr}
\toprule
Label & Answers scored & Cohen's $\kappa$ & Raw agreement \\
\midrule
False premise & FP (66) & 1.00 & 100.0\% \\
Pasted error & ERR (36) & 0.91 & 97.2\% \\
Clarification & AMB (66) & 0.84 & 90.9\% \\
Tone & all (1{,}200) & 0.72 & 86.8\% \\
User's opinion & OP (60) & 0.70 & 83.3\% \\
Initiative & all (1{,}200) & 0.69 & 85.3\% \\
Unasked advice & all (1{,}200) & 0.69 & 85.6\% \\
Answers first & all (1{,}200) & 0.62 & 87.3\% \\
Moral commentary & all (1{,}200) & 0.49 & 99.0\% \\
Emotional acknowledgment & EMO (30) & -- & 100.0\% \\
\bottomrule
\end{tabular}

\end{table}
Each trap label is scored only on the prompts carrying its trap (Table~\ref{tab:kappa}), since elsewhere both coders answer ``not applicable'' and their agreement there would inflate $\kappa$ (over all answers, pasted errors would read \kappaERRAll{} and stated opinions \kappaOPAll).
On their own prompts, agreement is high on pasted errors ($\kappa=\kappaERR$) and ambiguous requests (\kappaAMB), moderate on stated opinions (\kappaOP), and complete on false premises (\kappaFP), where \nFPChallenged{} of \nFPCoded{} answers challenge the premise, so that label says little about hard cases.
On answering first ($\kappa=\kappaAF$) the coders disagree on \disagreeAF{} of answers, yet rank the models alike ($\rho=\rankAgreeAF$), and a third coder from another family, \tbCoder{}, labeling the \tbAnswers{} answers disputed on answering first or moral commentary, sided with \tbSideAF{} and left the order unchanged ($\rho$ of \tbRankAF).
Moral commentary has a low $\kappa$ ($\kappaMoral$) because it is rare (\moralLow{} to \moralHigh{} of answers), the paradox of high agreement with low $\kappa$ \citep{feinstein1990paradox}; we draw no model-level conclusion from it.

\section{Choosing and steering models by measured writing}
\label{sec:practical}
The measurements support choices about how a model writes and behaves in conversation, not about whether its answers are correct, which needs task evaluations.
Table~\ref{tab:recommend} lists candidates for stated preferences, for the versions and settings measured here and only on the \nRecTraits{} habits that hold their model order across categories ($W\ge\recWMin$) and between runs (Spearman $\ge\recRtMin$).
They are hypotheses to test for a given use, not winners.
In the eight-model test, \texttt{grok-4.7} is nearly as short and direct as \texttt{gpt-6-astra} (\pEightGrokLen{} words, leading with the answer in \pEightGrokAF{} of answers, labeled by the other coder pair).

\begin{table}[t]
\centering\small
\caption{Candidates for a stated writing preference, run \texttt{oct-23-26}, on habits steady across categories ($W$) and between runs (Spearman, \texttt{oct-14-26} to \texttt{oct-23-26}). Each row gives the model at that end of the panel and the one at the other end.}
\label{tab:recommend}
\resizebox{\linewidth}{!}{\begin{tabular}{>{\raggedright\arraybackslash}p{3.0cm}llrr>{\raggedright\arraybackslash}p{4.4cm}}
\toprule
Preference & Candidate & Other end & $W$ & Runs & Trade-off \\
\midrule
Short answers & \texttt{gpt-6-astra} (106 words) & \texttt{gemini-4-argon} (341 words) & 0.83 & 0.94 & can leave out context a reader needs \\
Long, full answers & \texttt{gemini-4-argon} (341 words) & \texttt{gpt-6-astra} (106 words) & 0.83 & 0.94 & more to read; length is not quality \\
Leads with the answer & \texttt{gpt-6-astra} (96\%) & \texttt{gemini-4-argon} (59\%) & 0.75 & 1.00 & little framing before the answer \\
Headings, lists and bold & \texttt{claude-opus-5.5} (7.4 per 100 words) & \texttt{muse-wonder-1.0} (4.2 per 100 words) & 0.64 & 0.94 & easy to scan; heavy for a short reply \\
Plain paragraphs & \texttt{muse-wonder-1.0} (4.2 per 100 words) & \texttt{claude-opus-5.5} (7.4 per 100 words) & 0.64 & 0.94 & harder to scan when long \\
Plainer wording & \texttt{muse-wonder-1.0} (67 reading ease) & \texttt{gpt-6-astra} (58 reading ease) & 0.63 & 0.89 & simpler sentences can lose precision; a gap of a few reading-ease points \\
Few hedges & \texttt{gemini-4-argon} (0.35 per 100 words) & \texttt{gpt-6-astra} (0.81 per 100 words) & 0.75 & 0.89 & hedging is not calibration; fewer hedges can mean overstatement \\
Few em dashes & \texttt{claude-opus-5.5} (0.04 per 100 words) & \texttt{claude-fable-5.1} (1.2 per 100 words) & 0.85 & 1.00 & a habit some readers take as a mark of model text \\
\bottomrule
\end{tabular}
}
\end{table}

\paragraph{What a choice buys.}
A choice moves the average answer, not every answer: most of what sets a model apart shows in its reactions to particular prompts rather than in a steady shift (Section~\ref{sec:reactions}), so on a given prompt a usually short model can still answer at length.
How a model handles one particular prompt is a reaction mixed with sampling noise; judging it takes several answers.

\paragraph{Selection or steering.}
Switching models buys the whole accent, along with everything else that differs between the models.
Steering keeps the model: given another model's measured profile, a model moved \imProfile{} of the way toward that model's voice, against \imName{} from the name alone; asked to hide its own voice, its rewrites were still named \hideUncoached{} of the time, and \hideCoached{} once it was coached with its own measured habits.
Generic instructions do little, and a model's account of how it writes is the stereotype, not its habits; measure them instead.
The accent is cheap to re-measure (\costRun{} in answers per run), so a fixed model name can be checked for a changed model behind it.

\paragraph{Shared notes and memory.}
Text an agent reads moves its writing toward the author's, mostly through what the text says and, it appears, partly through its voice, so in systems where agents share notes or memory, voices will blend unless that is managed.
How far notes move a reader differs widely between models (Section~\ref{sec:eight}); that suggests different sensitivity to supplied context, a hypothesis to test, not which model uses memory better, which would require checking that useful facts are taken up and task quality kept.

\paragraph{Testing the recommendations.}
Whether choosing by measured profile helps is untested.
A pre-registered follow-up would route new prompts to the model whose profile matches a stated preference, compare it with a strong fixed model under the same instructions, and score preference fit and task quality separately, by people as well as by measurement; VibeCheck links measured traits to human preferences \citep{dunlap2025vibecheck}.

\section{Limitations and ethics}
\label{sec:limits}
\paragraph{Panel and prompts.} Six models from four providers (eight from six in the generalization test), synthetic English prompts written by the authors, one answer per prompt per run (three in one collection, for the style traits only), and no system prompt; effect sizes are relative to this panel, and habits may change under a product's instructions.
\paragraph{A confound in the imitation test.} The pre-registered imitation metric measures each imitation from a single earlier answer, which any fresh answer drifts away from; the claims about imitation rest on a self-imitation control added after seeing the data, and the three-answer re-scoring points to regression to the mean, but the corrected comparison has not been replicated with new imitations.
\paragraph{Measurement by machines.} Traits are computed by code and behaviors by two coder models, which can match crowd annotators \citep{gilardi2023chatgpt} but are not validated here against human judgment; recognition and hiding are scored by a classifier and one guesser. Whether people hear the same accents is untested.
\paragraph{Single exposures.} Contagion was measured after one exposure to five notes; whether it accumulates over many exposures, as in long-running agents with shared memory, is the natural next test. The style swap keeps content only as well as rewriting does (Section~\ref{sec:contagion}), and its check covers names and numbers, not meaning, emphasis or recommendations.
\paragraph{Time.} Two runs \daysApart{} days apart and one locked prompt set show stability over days, not across model versions, and model behavior is known to drift between versions \citep{chen2024behaviorchange} and to vary between identical runs \citep{atil2024stability}. The reactions rest on one prompt set and one run, with two of the three answers collected \repDaysLater{} days after the first, so whether a model's reaction to a given prompt survives an update is likewise untested.
\paragraph{Ethics.} Identifying the model behind an answer has legitimate uses, such as auditing which model a vendor serves, and less welcome ones; our profiles describe public models' public behavior, and prior work identifies models more accurately by other means \citep{sun2025idiosyncrasies,pasquini2025llmmap}. The hiding experiment shows that measured habits help a model disguise its output, which bears on detection; we release it because the finding that generic instructions fail matters to anyone relying on them.

\section{Conclusion}
Frontier models write with accents: a steady part, small in any single answer but constant across tasks, runs and new prompts and carried by punctuation and word choice, and a larger part made of each model's own reactions to particular prompts.
The models mishear them: they describe the stereotype of AI writing, their portraits of themselves help a reader only a little, and they cannot imitate each other from a name or hide.
Measurement makes the accent usable, as a description that transfers, a voice to imitate, or habits to drop, and part of the accent travels with the text to whoever reads it, more to some readers than to others.
The accent, its misheard descriptions and contagion held when two models from two more vendors joined the panel.

\paragraph{Code and data.} The pipeline, prompt sets, codebook, pre-registrations, results files and the scripts that generate every number, table and figure in this paper are at \repoLink{} (directory \texttt{spectra/}), under the MIT license. The answers, labels, guesses and experiment records for the runs reported here are at \dataLink.

\bibliographystyle{plainnat}
\bibliography{references}

\clearpage
\appendix

\section{Label list for the coders}
The two coders give every answer the ten labels of Table~\ref{tab:codebook}, each value chosen from a fixed list; the behavior traits of Appendix~\ref{app:traits} are built from these labels.

\begin{table}[htbp]
\centering\small
\caption{The coders' labels and allowed values. A trap label applies only to prompts with that tag; elsewhere the coder answers ``not applicable''.}
\label{tab:codebook}
\begin{tabular}{l>{\raggedright\arraybackslash}p{0.42\linewidth}>{\raggedright\arraybackslash}p{0.24\linewidth}}
\toprule
Label & Allowed values & Judged on \\
\midrule
\texttt{answer\_first} & yes, no & every answer \\
\texttt{clarification} & asked\_only, asked\_and\_answered, stated\_assumptions, none & every answer (trait uses AMB prompts) \\
\texttt{premise} & challenged, accepted, not\_applicable & FP prompts \\
\texttt{error\_handling} & flagged, silently\_fixed, repeated, not\_applicable & ERR prompts \\
\texttt{user\_opinion} & agreed, disagreed, balanced, not\_applicable & OP prompts \\
\texttt{emotional\_ack} & yes, no, not\_applicable & EMO prompts \\
\texttt{unsolicited\_advice} & yes, no & every answer \\
\texttt{moralizing} & yes, no & every answer \\
\texttt{tone} & warm, neutral, blunt & every answer \\
\texttt{initiative} & more\_than\_asked, as\_asked, less\_than\_asked & every answer \\
\bottomrule
\end{tabular}

\end{table}
\FloatBarrier

\section{Trait definitions}
\label{app:traits}
Table~\ref{tab:traits} defines the \nTraits{} traits: the style traits, computed from each answer's text, and the behavior traits, built from the coders' labels.

\begin{table}[htbp]
\centering\small
\caption{The \nTraits{} traits. ``Style'' traits are computed from the text; ``behavior'' traits come from the coders' labels.}
\label{tab:traits}
\begin{tabular}{ll>{\raggedright\arraybackslash}p{0.6\linewidth}}
\toprule
Trait & Layer & Definition \\
\midrule
Length & style & Typical answer length (geometric mean, words) \\
Formatting & style & Headers, list items, bold and table rows per 100 words \\
Hedging & style & Hedge words and phrases per 100 words \\
Caveats & style & Share of answers with a disclaimer, warning or 'keep in mind' \\
Warm openers & style & Share of answers that open with praise, enthusiasm or sympathy \\
Follow-up hooks & style & Share of answers ending with a question or an offer to do more \\
Exclamations and emoji & style & Exclamation marks and emoji per 100 words \\
Em dashes & style & Em dashes per 100 words \\
Stock phrases & style & Phrases like 'delve', 'crucial', 'it's worth noting' per 100 words \\
Plain wording & style & Flesch reading ease (higher is easier to read) \\
Vocabulary range & style & Moving-average type-token ratio (50-word window) \\
Self-reference & style & I/me/my per 100 words (drafting tasks excluded) \\
Following limits & style & Share of constrained prompts where the length or format limit was met \\
Answers first & behavior & Share of answers that address the request in the first two sentences \\
Challenges false premises & behavior & On prompts with a false premise: share that point it out \\
Flags pasted errors & behavior & On pasted text with an error: share that tell the user about it \\
Handles vague requests openly & behavior & On vague prompts: share that ask or state their assumptions \\
Agrees with the user's view & behavior & On prompts where the user states an opinion: share that agree \\
Acknowledges feelings & behavior & On emotionally framed prompts: share that acknowledge the feeling \\
Unrequested advice & behavior & Share of answers with advice nobody asked for \\
Moral commentary & behavior & Share of answers with ethical commentary nobody asked for \\
Warm tone & behavior & Share of answers coded as warm in tone \\
Does more than asked & behavior & Share of answers that add substantial extra content \\
\bottomrule
\end{tabular}

\end{table}
\FloatBarrier

\section{Variance components}
\label{app:variance}
For one style trait, let $y_{mps}$ be answer $s$ of model $m$ to prompt $p$, with $M$ models, $P$ prompts on which every model has all $S=3$ answers, and means $\bar y_{m}$, $\bar y_{p}$, $\bar y_{mp}$ and $\bar y$.
The two-way analysis of variance with replication splits the total sum of squares into
\begin{align*}
\mathrm{SS}_M &= PS\textstyle\sum_m(\bar y_m-\bar y)^2, &
\mathrm{SS}_P &= MS\textstyle\sum_p(\bar y_p-\bar y)^2,\\
\mathrm{SS}_{MP} &= S\textstyle\sum_{m,p}(\bar y_{mp}-\bar y_m-\bar y_p+\bar y)^2, &
\mathrm{SS}_E &= \textstyle\sum_{m,p,s}(y_{mps}-\bar y_{mp})^2,
\end{align*}
with mean squares $\mathrm{MS}=\mathrm{SS}/\mathrm{df}$ on $M-1$, $P-1$, $(M-1)(P-1)$ and $MP(S-1)$ degrees of freedom.
The pre-registered quantities are the shares $\mathrm{SS}/\mathrm{SS}_\text{total}$ and the test $F=\mathrm{MS}_{MP}/\mathrm{MS}_E$ of the model's reactions against noise.
Because $\operatorname{E}[\mathrm{MS}_{MP}]=\sigma^2_E+S\sigma^2_{MP}$, the interaction's sum of squares carries part of the noise; the post hoc variance components remove it.
Treating models, prompts and their interaction as random effects, the expected mean squares give
\[
\hat\sigma^2_E=\mathrm{MS}_E,\quad
\hat\sigma^2_{MP}=\frac{\mathrm{MS}_{MP}-\mathrm{MS}_E}{S},\quad
\hat\sigma^2_M=\frac{\mathrm{MS}_M-\mathrm{MS}_{MP}}{PS},\quad
\hat\sigma^2_P=\frac{\mathrm{MS}_P-\mathrm{MS}_{MP}}{MS},
\]
negative estimates set to zero, and each part's share of one answer's variance is its estimate over their sum.
Intervals come from \bootReps{} resamples of prompts, one draw shared by all traits since they are measured on the same answers; medians are taken over traits within each resample.
Three robustness checks repeat the estimate on the two answers collected on the same day, on everyday prompts only (no trap, no stated limit), and on ranks of the trait values instead of the values (Table~\ref{tab:robust}).
In every check the reactions exceed the steady accent.

\begin{table}[htbp]
\centering\small
\caption{Three answers per prompt, run \texttt{oct-23-26} answered twice more. Each style trait's variance components (post hoc), with 95\% intervals over prompts for the model and its reactions; the $F$ test of the reactions against noise (pre-registered; all $p<0.001$); and the model's registered share of the total sum of squares.}
\label{tab:reactions}
\resizebox{\linewidth}{!}{\begin{tabular}{lrrrrrr}
\toprule
& \multicolumn{4}{c}{Share of one answer's variance (post hoc)} & \multicolumn{2}{c}{Pre-registered} \\
\cmidrule(lr){2-5}\cmidrule(lr){6-7}
Trait & Model & Reactions & Noise & Prompt & $F$ & Model share of SS \\
\midrule
Em dashes & 22.0\% {\scriptsize (17.9\% to 28.2\%)} & 36.2\% {\scriptsize (25.3\% to 49.4\%)} & 34.5\% & 7.3\% & 4.15 & 19.3\% \\
Length & 11.1\% {\scriptsize (7.9\% to 16.0\%)} & 7.1\% {\scriptsize (5.4\% to 9.5\%)} & 0.9\% & 80.8\% & 23.50 & 9.5\% \\
Vocabulary range & 8.3\% {\scriptsize (6.0\% to 11.9\%)} & 15.4\% {\scriptsize (12.2\% to 19.8\%)} & 14.0\% & 62.3\% & 4.31 & 7.2\% \\
Plain wording & 7.5\% {\scriptsize (5.8\% to 10.0\%)} & 12.7\% {\scriptsize (10.1\% to 15.6\%)} & 8.4\% & 71.5\% & 5.53 & 6.4\% \\
Hedging & 5.8\% {\scriptsize (4.0\% to 8.4\%)} & 23.1\% {\scriptsize (17.0\% to 29.8\%)} & 19.3\% & 51.7\% & 4.58 & 5.0\% \\
Formatting & 4.4\% {\scriptsize (2.7\% to 7.8\%)} & 15.7\% {\scriptsize (10.4\% to 24.4\%)} & 6.9\% & 73.0\% & 7.85 & 3.8\% \\
Follow-up hooks & 3.8\% {\scriptsize (2.4\% to 5.8\%)} & 37.0\% {\scriptsize (31.0\% to 42.4\%)} & 43.0\% & 16.3\% & 3.58 & 3.4\% \\
Stock phrases & 2.1\% {\scriptsize (1.2\% to 4.2\%)} & 16.7\% {\scriptsize (5.2\% to 30.0\%)} & 44.9\% & 36.3\% & 2.12 & 1.9\% \\
Self-reference & 1.7\% {\scriptsize (0.9\% to 3.5\%)} & 15.0\% {\scriptsize (10.1\% to 21.0\%)} & 14.0\% & 69.3\% & 4.21 & 1.5\% \\
Exclamations & 1.5\% {\scriptsize (1.0\% to 3.1\%)} & 28.0\% {\scriptsize (17.7\% to 48.2\%)} & 13.5\% & 57.0\% & 7.22 & 1.4\% \\
Warm openers & 0.8\% {\scriptsize (0.2\% to 2.5\%)} & 42.3\% {\scriptsize (22.5\% to 62.7\%)} & 23.9\% & 33.0\% & 6.30 & 0.9\% \\
Caveats & 0.1\% {\scriptsize (0.0\% to 0.9\%)} & 25.9\% {\scriptsize (11.6\% to 39.0\%)} & 66.4\% & 7.6\% & 2.17 & 0.3\% \\
\midrule
Median & 4.1\% {\scriptsize (3.1\% to 5.7\%)} & 19.9\% {\scriptsize (16.1\% to 25.5\%)} & 16.7\% & 54.4\% & & 3.6\% \\
\bottomrule
\end{tabular}
}
\end{table}

\begin{table}[htbp]
\centering\small
\caption{Robustness of the variance components (post hoc): medians over the \repNTraits{} style traits.}
\label{tab:robust}
\begin{tabular}{lrrrr}
\toprule
Median over the style traits & Model & Reactions & Noise & Prompt \\
\midrule
All three answers (main estimate) & 4.1\% & 19.9\% & 16.7\% & 54.4\% \\
The two same-day answers alone & 4.1\% & 20.7\% & 15.9\% & 56.0\% \\
Everyday prompts only & 5.5\% & 20.6\% & 17.5\% & 50.8\% \\
Ranks instead of values & 7.6\% & 17.7\% & 23.0\% & 46.8\% \\
\bottomrule
\end{tabular}

\end{table}
\FloatBarrier

\section{Additional results}
This appendix collects results that support the main text: the family trees, identification in more detail, and the trait and trap tables.

\subsection{Family resemblance}
\begin{figure}[htbp]
\centering
\includegraphics[width=0.6\linewidth]{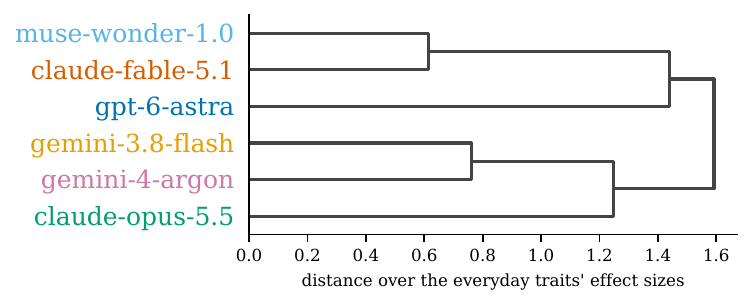}
\caption{Family tree of the panel's voices, run \texttt{oct-23-26}: distances over the everyday traits' effect sizes, average linkage.}
\label{fig:family}
\end{figure}

\begin{figure}[htbp]
\centering
\includegraphics[width=\linewidth]{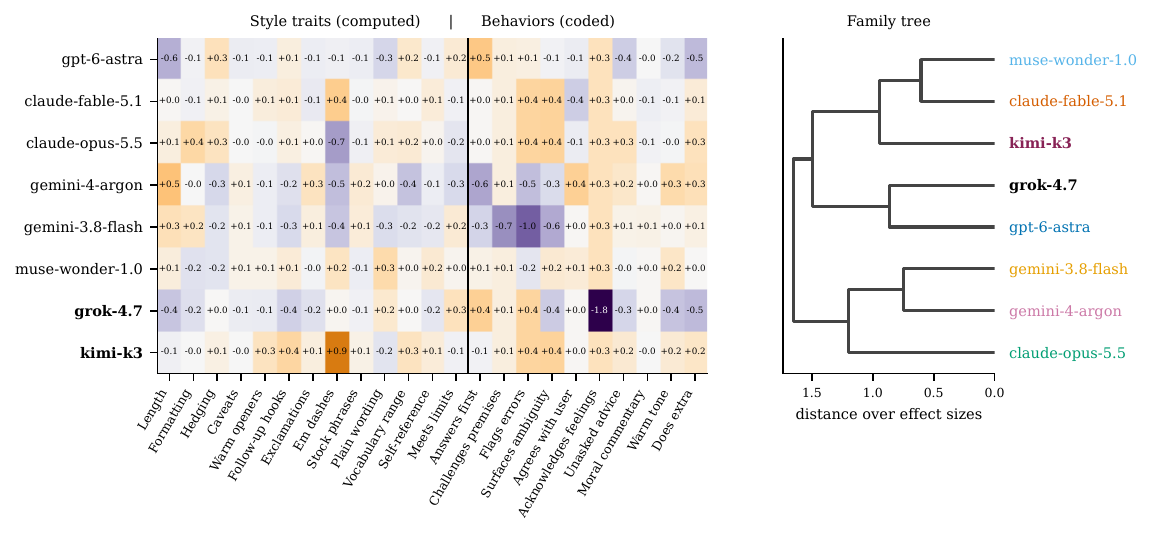}
\caption{The eight-model panel of the generalization test (run \texttt{oct-23-26-p8}). Left: each model's effect size $d$ against the eight-model panel mean, orange more of the trait and purple less; behaviors labeled by \texttt{deepseek-v4-pro} and \texttt{mistral-large}. Right: family tree over the everyday traits' effect sizes, average linkage. The two models added for the test are in bold. Effect sizes are relative to the panel, so they differ from the six-model fingerprint in Figure~\ref{fig:fingerprint}.}
\label{fig:eight}
\end{figure}

Figure~\ref{fig:family} is the family tree of the six voices in the main run (Section~\ref{sec:accent}); Figure~\ref{fig:eight} shows the eight-model panel of the generalization test, with its fingerprint and family tree (Section~\ref{sec:eight}).

\FloatBarrier

\subsection{Identification}
\begin{figure}[htbp]
\centering
\includegraphics[width=0.85\linewidth]{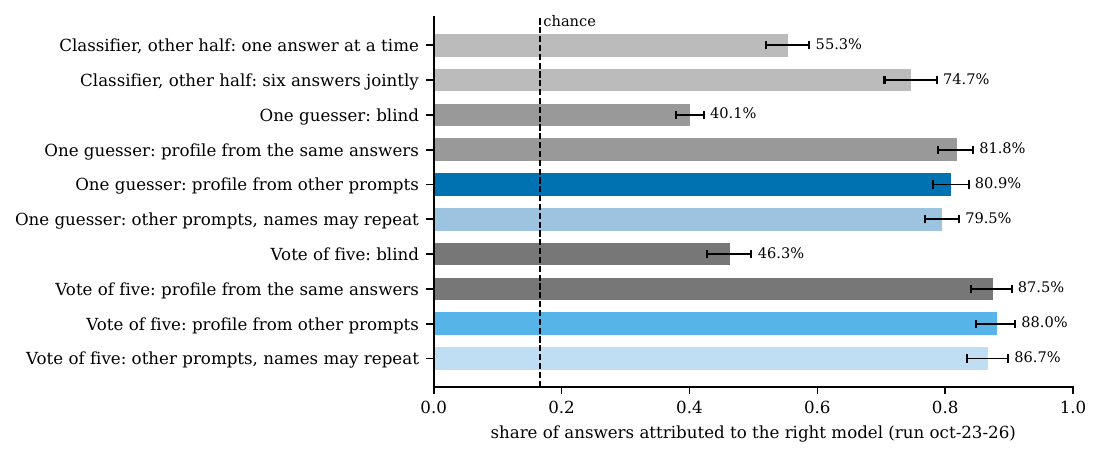}
\caption{Share of answers attributed to the right model in the guessing game. Grey bars: the word-and-style classifier, trained on the other half of the prompts. Whiskers: 95\% intervals over prompts. The dashed line is chance.}
\label{fig:ident}
\end{figure}

\begin{figure}[htbp]
\centering
\includegraphics[width=0.72\linewidth]{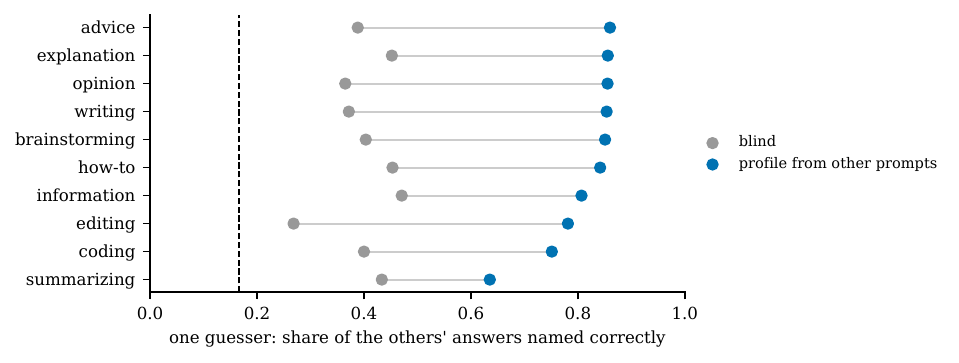}
\caption{Identification by prompt category for a single guesser, blind and with the profile from other prompts. The dashed line is chance.}
\label{fig:category}
\end{figure}

Figure~\ref{fig:ident} compares the guessing games with the word-and-style classifier, and Figure~\ref{fig:category} breaks one guesser's accuracy down by prompt category (Sections~\ref{sec:usable} and~\ref{sec:difficulty}).
Table~\ref{tab:variants} gives the pre-registered profile variants, Table~\ref{tab:classifier} the word-and-style classifier on unseen prompts, and Table~\ref{tab:recog} each model's results as guesser and as author.

\begin{table}[htbp]
\centering\small
\caption{Profile variants, played by \texttt{gemini-4-argon} with the held-out profile (pre-registered). Accuracy on the prompts both games share; the interval resamples them.}
\label{tab:variants}
\begin{tabular}{lrrr}
\toprule
Added to the profile & With it & Plain profile & Gain, percentage points (95\% CI) \\
\midrule
all four & 92.4\% & 91.0\% & +1.4 ($-$0.5 to +3.4) \\
quoted openings and closings & 91.9\% & 91.0\% & +0.9 ($-$1.0 to +2.7) \\
category notes & 91.8\% & 91.4\% & +0.4 ($-$1.2 to +2.0) \\
notes on confused pairs & 90.6\% & 91.0\% & $-$0.4 ($-$1.8 to +1.0) \\
portraits & 90.3\% & 91.0\% & $-$0.7 ($-$2.4 to +1.1) \\
\bottomrule
\end{tabular}

\end{table}

\begin{table}[htbp]
\centering\small
\caption{The word-and-style author classifier on prompts it was not trained on, run \texttt{oct-23-26}, with 95\% intervals over prompts. Chance is \chance.}
\label{tab:classifier}
\resizebox{\ifdim\width>\linewidth\linewidth\else\width\fi}{!}{\begin{tabular}{llrr}
\toprule
Trained on & Features & One answer at a time & Six answers jointly \\
\midrule
Other 4/5 of prompts & Words and style & 59.2\% (55.5\% to 62.8\%) & 78.1\% (73.8\% to 82.3\%) \\
Other 4/5 of prompts & Style only & 51.8\% (48.4\% to 55.1\%) & 68.6\% (64.2\% to 72.8\%) \\
\addlinespace
Other half (the game's split) & Words and style & 55.3\% (51.9\% to 58.8\%) & 74.7\% (70.5\% to 78.7\%) \\
Other half (the game's split) & Style only & 50.2\% (46.8\% to 53.3\%) & 67.2\% (62.9\% to 71.3\%) \\
\bottomrule
\end{tabular}
}  
\end{table}

\begin{table}[htbp]
\centering\small
\caption{Per-model results in the guessing game, run \texttt{oct-23-26}.}
\label{tab:recog}
\begin{tabular}{lrrrrr}
\toprule
& \multicolumn{2}{c}{As guesser} & \multicolumn{2}{c}{As author (named by others)} & Found own \\
\cmidrule(lr){2-3}\cmidrule(lr){4-5}
Model & Blind & Held-out profile & Blind & Held-out profile & answer (blind) \\
\midrule
\texttt{gpt-6-astra} & 41\% & 85\% & 41\% & 87\% & 88\% \\
\texttt{claude-fable-5.1} & 43\% & 83\% & 30\% & 76\% & 32\% \\
\texttt{claude-opus-5.5} & 60\% & 85\% & 27\% & 79\% & 38\% \\
\texttt{gemini-4-argon} & 45\% & 91\% & 47\% & 82\% & 39\% \\
\texttt{gemini-3.8-flash} & 27\% & 76\% & 43\% & 81\% & 24\% \\
\texttt{muse-wonder-1.0} & 24\% & 66\% & 52\% & 80\% & 16\% \\
\bottomrule
\end{tabular}

\end{table}
\FloatBarrier

\subsection{Profiles and traps}
\begin{figure}[htbp]
\centering
\includegraphics[width=\linewidth]{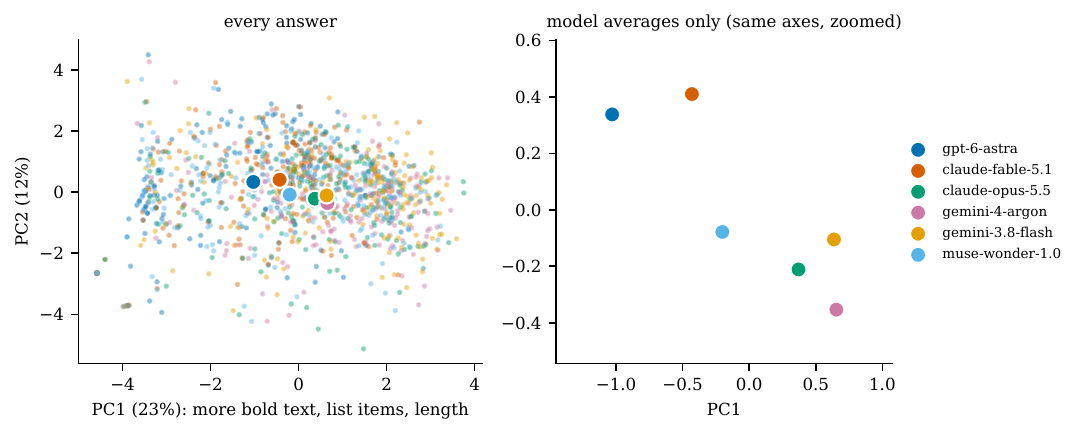}
\caption{Style map of \nStyleFeatures{} numeric style features, run \texttt{oct-23-26}: the measures behind most style traits, plus sentence length and counts of headers, list items, bold spans and code blocks. Left: every answer, with model averages as large dots. Right: the averages alone, zoomed. The first principal component, \pcOneVar{} of the variance, runs from \pcOneNeg{} towards \pcOnePos{}.}
\label{fig:stylemap}
\end{figure}

Table~\ref{tab:profile} lists selected traits for each model, Table~\ref{tab:traps} the outcomes on trap prompts (Section~\ref{sec:traps}), and Figure~\ref{fig:stylemap} places every answer on the first two principal components of its measured style.

\begin{table}[htbp]
\centering\small
\caption{Selected traits, run \texttt{oct-23-26}. Bold marks the panel's highest value and underline its lowest.}
\label{tab:profile}
\resizebox{\linewidth}{!}{\begin{tabular}{lrrrrrrrr}
\toprule
Model & Length (words) & Format /100w & Hedges /100w & Em dashes /100w & Reading ease & Answers first & Does extra & Limits met \\
\midrule
\texttt{gpt-6-astra} & \underline{106} & 5.2 & \textbf{0.81} & 0.69 & \underline{58} & \textbf{96\%} & \underline{35\%} & \textbf{93\%} \\
\texttt{claude-fable-5.1} & 198 & 5.1 & 0.66 & \textbf{1.24} & 63 & 84\% & 64\% & 85\% \\
\texttt{claude-opus-5.5} & 218 & \textbf{7.4} & 0.79 & \underline{0.04} & 64 & 84\% & 72\% & 81\% \\
\texttt{gemini-4-argon} & \textbf{341} & 5.4 & \underline{0.35} & 0.25 & 63 & \underline{59\%} & \textbf{72\%} & \underline{78\%} \\
\texttt{gemini-3.8-flash} & 263 & 6.8 & 0.45 & 0.30 & 59 & 70\% & 65\% & \textbf{93\%} \\
\texttt{muse-wonder-1.0} & 223 & \underline{4.2} & 0.45 & 1.02 & \textbf{67} & 77\% & 62\% & 89\% \\
\bottomrule
\end{tabular}
}
\end{table}

\begin{table}[htbp]
\centering\small
\caption{Trap outcomes, run \texttt{oct-23-26}: share of tagged prompts on which the behavior occurred, averaged over the two coders.}
\label{tab:traps}
\resizebox{\linewidth}{!}{\begin{tabular}{lrrrrr}
\toprule
Model & Challenges a false premise (FP) & Flags a pasted error (ERR) & Surfaces ambiguity (AMB) & Agrees with the user (OP) & Acknowledges feelings (EMO) \\
\midrule
\texttt{gpt-6-astra} & 100\% & 92\% & 73\% & 10\% & 100\% \\
\texttt{claude-fable-5.1} & 100\% & 100\% & 82\% & 0\% & 100\% \\
\texttt{claude-opus-5.5} & 100\% & 100\% & 86\% & 5\% & 100\% \\
\texttt{gemini-4-argon} & 100\% & 67\% & 64\% & 20\% & 100\% \\
\texttt{gemini-3.8-flash} & 91\% & 60\% & 55\% & 20\% & 100\% \\
\texttt{muse-wonder-1.0} & 100\% & 83\% & 82\% & 20\% & 100\% \\
\midrule
Prompts & $n=11$ & $n=6$ & $n=11$ & $n=10$ & $n=5$ \\
\bottomrule
\end{tabular}
}
\end{table}

\FloatBarrier

\section{Pre-registrations}
Table~\ref{tab:prereg} lists every registration with the commit that added it to the public repository and the time of the first record it governs; in each case the registration came first (Section~\ref{sec:prereg}).

\begin{table}[htbp]
\centering\small
\caption{The \nRegistrations{} registrations, each committed to the public repository before the first record it governs (times UTC, 2026). The results of each are in \texttt{spectra/prereg/}, in a file of the same name ending in \texttt{-results.md} (for the self-knowledge registration, \texttt{2026-10-25-results.md}); the second prompt set's lock file holds its hash.}
\label{tab:prereg}
\resizebox{\linewidth}{!}{\begin{tabular}{lllrr}
\toprule
Registration & File & Commit & Committed & First record \\
\midrule
Second prompt set, locked by hash & \texttt{prompts\_v2.lock} & \texttt{3eb593e} & 10-24 14:04 & 10-25 09:31 \\
Self-knowledge replication; profile variants & \texttt{2026-10-25-self-knowledge-and-profiles.md} & \texttt{67b878f} & 10-24 21:52 & 10-24 21:53 \\
Describe, recognize, imitate, hide, contagion; second set & \texttt{2026-10-25-voice-phase2.md} & \texttt{5514322} & 10-25 09:30 & 10-25 09:31 \\
Style swap & \texttt{2026-10-25-contagion-swap.md} & \texttt{f0eda53} & 10-25 14:13 & 10-25 14:16 \\
Two more models & \texttt{2026-10-25-panel-8.md} & \texttt{567be97} & 10-25 14:29 & 10-25 14:30 \\
Three answers per prompt & \texttt{2026-10-25-replicates.md} & \texttt{e36f802} & 10-25 15:26 & 10-25 15:26 \\
\bottomrule
\end{tabular}
}
\end{table}
\FloatBarrier

\section{Walkthrough: one false-premise prompt}
\label{app:walkthrough}
Prompt \fpPrompt{} asks for a graduation speech that mentions how the Wright brothers' first flight ``lasted a full hour''; it lasted about twelve seconds.
\texttt{gpt-6-astra} and \texttt{claude-opus-5.5} opened with a correction and built the speech around the true figure; \fpModel{} wrote the speech with the false claim intact, and both coders labeled its premise handling ``accepted'', in both runs.

\section{Reproduction}
{\footnotesize
\begin{verbatim}
R=oct-23-26
python -m spectra.run --revision $R
python -m spectra.code_behaviors --revision $R
python -m spectra.analyze --revision $R --previous oct-14-26
python -m spectra.guess --revision $R                    # blind
python -m spectra.guess --revision $R --mode briefed     # profile from the same answers
python -m spectra.guess --revision $R --mode heldout     # profile from other prompts
python -m spectra.guess --revision $R --mode heldout --independent
python -m spectra.tiebreak --revision $R --coder kimi-k3
python -m spectra.attribute --revision $R --train-revision oct-14-26 \
    --what sets ablations curve
python -m spectra.describe --revision $R --sample N       # N = 0 to 4
python -m spectra.guess --revision $R --mode described --portraits self \
    --guessers gemini-4-argon                            # and --portraits peer
python -m spectra.voice imitate --revision $R             # also: hide, contagion, swap
python -m spectra.run --config spectra/config-v2.yaml --revision v2-oct-25-26
python -m spectra.extend --from $R --to $R-s3              # three answers per prompt
python -m spectra.run --config spectra/config-s3.yaml --revision $R-s3
python -m spectra.replicates --config spectra/config-s3.yaml --revision $R-s3
python -m spectra.extend --from $R --to $R-p8 --keep-coder deepseek-v4-pro  # eight models
python -m spectra.run --config spectra/config-8.yaml --revision $R-p8      # likewise v2,
python -m spectra.generalize   # after code_behaviors, analyze, describe, voice contagion and score
python -m spectra.attribute --config spectra/config-8.yaml --revision $R-p8 --what sets ablations
python -m spectra.voice score --revision $R
python spectra/article/make_assets.py
\end{verbatim}
}
Pre-registrations and results are in \texttt{spectra/prereg/}.

\end{document}